\documentclass{article}

\usepackage[preprint]{cpal_2027}

\usepackage{url}
\usepackage{amsmath,amssymb,amsthm}
\usepackage{graphicx,booktabs,xcolor}
\usepackage{placeins}
\usepackage[hidelinks]{hyperref}
\newtheorem{appxproposition}{Proposition}[section]

\title{The Finite Convex Geometry of Text Embeddings}

\author{%
  Ryunosuke Abe, ~Takatomi Kubo, ~Kazushi Ikeda \\
  Nara Institute of Science and Technology \\
  \texttt{abe.ryunosuke.at2@naist.ac.jp, takatomi-k@is.naist.jp,
  i.kazushi@naist.ac.jp}
}

\begin{document}

\maketitle

\begin{abstract}
How is linearly readable semantic information organized within embedding spaces, and which aspects are shared across models? 
Linear decodability alone does not characterize geometric organization, and even identical predictive behavior leaves coordinate ambiguity in learned representations.
We focus on convex combinations, which commute with affine transformations and readouts while preserving mixture coefficients.
This motivates geometric analysis via affine readouts within models and testing whether independently fitted models share convex structure without estimating coordinate alignment.
Using archetypal analysis, we construct finite convex representations with a small set of archetypes estimated within the data's convex hull from embedding geometry alone.
In multiple embedding models, this convex approximation largely preserves classification performance and relative score structure across labels.
Although individual archetypes are selective for specific labels, almost all documents are represented by convex mixtures of archetypes with different predicted labels.
These mixtures outperform discrete assignment to a single archetype and reflect continuous inter-label structure.
In cross-model comparisons, matching independently fitted archetypes solely via mixture coefficients on shared documents reveals geometric correspondence among strongly matched pairs and shared relative readout score profiles across labels.
Transferring mixture coefficients onto matched archetypes of another model predicts its relative scores, thus extending this correspondence to the document level.
These results suggest that the organization of linearly readable semantic information is reflected in the finite convex geometry of text embeddings, and that this structure is partly shared across models.
Finite convex representation thus offers a geometric framework for analyzing the shared semantic structure.
\end{abstract}

\section{Introduction}
\label{sec:introduction}
Recent work has documented representational alignment across neural networks trained with different data, architectures, and objectives. The Platonic Representation Hypothesis proposes that, as representational capacity grows, distinct models may converge toward shared statistical structure underlying the world \citep{huh2024platonic}. Representations from different language models can be approximately aligned through linear or affine mappings \citep{chen2025transferring,maystre2025,gorbett2026}. 
However, such alignment does not necessarily extend to all aspects of representational structure \citep{groger2026,you2026}. Understanding representational alignment therefore requires characterizing how information is organized within each representation space and identifying which structural properties are shared across models.

The Linear Representation Hypothesis (LRH) provides a natural starting point for understanding learned language representations. LRH models linguistic and semantic concepts as linear directions in representation space, and recent work extends this view to the polytope geometry of categorical concepts \citep{park2024linear,park2025geometry}. However, characterizing concept directions or label-defined polytopes alone does not explain how the observed document point cloud itself is organized relative to affine readouts.

Evaluating whether such structure is shared across models also requires accounting for coordinate ambiguity in representation space. Research on linear identifiability shows that, under suitable conditions, the representations of models with the same predictive distribution are identifiable up to an invertible linear transformation \citep{roeder2021linear,marconato2025all}. Even then, linear ambiguity remains, motivating a focus on relational properties preserved under coordinate transformations. In addition, because models in practice differ in training objectives, embedding dimensions, and normalization, we distinguish what coordinate transformations preserve from what is estimated under each model's metric.

In this work, we focus on convex combinations as a geometric framework for investigating the structure of text embeddings. The sum-to-one constraint ensures that a given convex combination is preserved under affine transformations with its mixture coefficients unchanged and likewise commutes with affine readouts. Unlike unconstrained low-rank approximations such as principal component analysis (PCA), convex representations based on vectors within the data convex hull prevent extrapolation. This containment property holds even when the mixture coefficients are transferred across models. Together, these properties motivate the use of convex representations to investigate how linearly readable information is organized within models and to compare and transfer such information across models without explicit coordinate alignment.

We construct finite convex representations via archetypal analysis (AA) \citep{cutler1994archetypal} and evaluate how linearly readable semantic information is organized within and shared across text embedding models on 20 Newsgroups \citep{lang1995newsweeder}. 
Within each model, convex mixtures of a small set of archetypes estimated without labels largely preserve classification performance and relative score structure while combining label-selective archetypes across multiple predicted labels. 
Across independently fitted models, matching archetypes solely via mixture coefficients recovers pairs that, among strongly matched pairs, closely align in direction and agree with one-to-one geometric matching after coordinate alignment, and reveals shared relative score profiles across all 20 labels.
Transferring mixture coefficients onto the matched target-model archetypes predicts the target model's document scores beyond same-label rematching, without using coordinate alignment.

\section{Related Work}
\label{sec:related_work}

\paragraph{Representational alignment and shared geometry.}
\label{par:representational_alignment}
Shared representational structure across models has been studied primarily via similarity matrices and neighborhood relations over corresponding inputs \citep{kornblith2019similarity,huh2024platonic}, alongside methods aligning embedding sets without known correspondences \citep{jha2025,schnaus2026}. Orthogonal and affine mappings have enabled cross-model text retrieval \citep{maystre2025} and the transfer of linear features and classifiers \citep{chen2025transferring,gorbett2026}, respectively, though their effectiveness varies substantially across text embedding model pairs \citep{hamideche2026}. Alignment assessments also depend on confounding by model scale \citep{groger2026}, semantic granularity \citep{koepke2026}, ordering versus distance-magnitude comparisons \citep{you2026}, and the distinctions resolved by a metric's transformation invariances \citep{kornblith2019similarity,williams2021}. Rather than relying on cross-model mappings or comparing similarity structures directly, we examine cross-model correspondence through independently fitted finite convex representations.

\paragraph{Linear semantic representations and identifiability.}
\label{par:linear_identifiability}
\citet{park2024linear} formalized linear representations from counterfactual concept pairs with a causal inner product linking probing and interventions, which \citet{park2025geometry} extended to categorical polytopes reflecting conceptual hierarchies. Conditions for linear identifiability have been established up to invertible linear transformations \citep{roeder2021linear} and extended to next-token predictors with different representation dimensions \citep{marconato2025all}, while subsequent work relates approximate predictive agreement to representational similarity \citep{nielsen2025,nielsen2026}. Complementing analyses of linear directions, we examine how finite convex approximations of the observed document point cloud couple with affine readouts.

\paragraph{Convex dictionaries and relative representations.}
\label{par:convex_dictionaries}
Archetypal analysis \citep{cutler1994archetypal} has been applied to document feature extraction \citep{morup2012archetypal}, latent dictionary learning within the data convex hull \citep{fel2025}, and layer-wise network interpretation \citep{wedenborg2026explaining}. Related cross-model methods compare relative similarities \citep{moschella2023relative} or least-squares reconstruction coefficients \citep{hamideche2026} over shared anchors, local token-embedding reconstructions \citep{lee2025}, or shared concept spaces trained across models \citep{thasarathan2025}. In contrast, we match independently fitted archetypes solely via mixture coefficients on shared validation data, and evaluate both geometric and classifier-score agreement under each model's linear classifier.

\section{Analytical Framework}
\label{sec:analytical_framework}

\subsection{Data-Grounded Finite Convex Representation}
\label{subsec:finite_convex_representation}
\begin{figure}[t]
  \centering
  \includegraphics[scale=1]{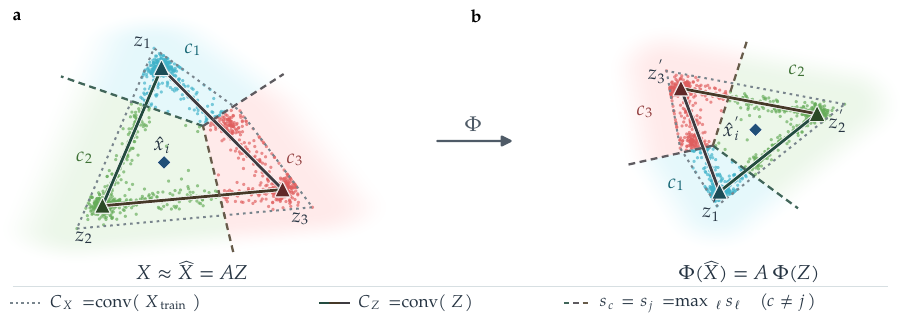}
  \caption[Finite convex mixtures and affine readouts]{\textbf{Illustrative  three-label example of finite convex mixtures and an affine readout.} (a) A convex mixture of three archetypes reconstructs a document embedding. (b) An invertible affine map \(\Phi\) preserves the mixture coefficients, giving \(\Phi(\widehat X)=A\,\Phi(Z)\). The corresponding readout   preserves label scores and decision regions.}
  \label{fig:finite_convex_framework}
\end{figure}

Let \(X_{\mathrm{train}}\in\mathbb R^{N\times d}\) and \(X\in\mathbb R^{n\times d}\) denote matrices whose rows are the document embeddings of the training data and the documents to be approximated, respectively. Let \(z_1,\ldots,z_K\) be the \(K\) archetypes estimated by AA, stacked as rows of \(Z\in\mathbb R^{K\times d}\), and let \(\Delta^{r-1}\) denote the probability simplex of \(r\) nonnegative entries summing to one. Here \(B_{kt}\) is the construction coefficient weighting training document \(t\) in forming archetype \(k\), and \(a_{ik}\) is the mixture coefficient assigned to archetype \(k\) when approximating document \(i\). Writing \(C_X=\operatorname{conv}(X_{\mathrm{train}})\) for the training convex hull and \(C_Z=\operatorname{conv}(Z)=\{aZ\mid a\in\Delta^{K-1}\}\) for the archetype polytope gives
\begin{equation}
 Z=BX_{\mathrm{train}},\qquad \hat X=AZ,\qquad
 B_{k:}\in\Delta^{N-1},\quad a_i=A_{i:}\in\Delta^{K-1},\label{eq:aa_factorization}
\end{equation}
so that each document reconstruction satisfies \(\hat x_i=a_iZ=(a_iB)X_{\mathrm{train}}\in C_Z\subseteq C_X\) (Figure~\ref{fig:finite_convex_framework}\textup{a}). Under \(C_Z\subseteq C_X\), every affine inequality satisfied on the training data is preserved throughout \(C_Z\), and hence on all reconstructions. Moreover, when the archetypes are affinely independent (\(\operatorname{rank}([Z,\mathbf1_K])=K\)), the mixture coefficients are unique for every point in \(C_Z\).

\subsection{Affine Readouts and Semantic Relations}
\label{subsec:affine_readouts}
For each model, we consider an affine readout \(S\) scoring \(M\geq2\) labels. For any \(m\)-row embedding matrix \(U\in\mathbb R^{m\times d}\), given weights \(W\in\mathbb R^{d\times M}\) and intercept \(b\in\mathbb R^M\), we define \(S(U)=UW+\mathbf 1_m b^\top\in\mathbb R^{m\times M}\) and take the predicted label of each input \(u\) to be \(\arg\max_c s_c(u)\), where \(s_c\) is the score for label \(c\). Within each model, we apply the same readout to the original embeddings \(X\), the archetypes \(Z\), and the reconstructed embeddings \(\hat X\).
Because every row of \(A\in\mathbb R^{n\times K}\) and \(B\in\mathbb R^{K\times N}\) sums to one (\(A\mathbf 1_K=\mathbf 1_n,\ B\mathbf 1_N=\mathbf 1_K\)), we have \(A(\mathbf 1_K b^\top)=\mathbf 1_n b^\top\), so convex combinations commute with \(S\):
\begin{equation}
 S(\hat X)=AZW+\mathbf 1_n b^\top=A(ZW+\mathbf 1_K b^\top)=A S(Z),\qquad S(Z)=B S(X_{\mathrm{train}}).\label{eq:readout_mixtures}
\end{equation}
Thus, reconstruction scores are convex combinations of archetype scores with the same mixture coefficients.
The same sum-to-one constraint allows us to account for coordinate ambiguity in representation space.
For a fixed convex decomposition, any affine map \(\Phi\) applied row-wise yields \(\Phi(\hat X)=A\Phi(Z)\), preserving the mixture coefficients \(A\).
Score preservation additionally requires consistent transport of the readout: for invertible \(\Phi\), the unique affine readout \(S'=S\circ \Phi^{-1}\) satisfies \(S'(\Phi(x))=S(x)\) for all \(x\in\mathbb R^d\), yielding \(S'(\Phi(\hat X))=AS'(\Phi(Z))=AS(Z)\) and preserving decision regions (Figure~\ref{fig:finite_convex_framework}\textup{b}).

\subsection{Relational Structure and Cross-Model Comparability}
\label{subsec:cross_model_comparability}
Motivated by empirical evidence for approximate linear or affine alignment across independently trained models, we consider an affine map \(T\) between their embedding spaces.
By the properties established in Section~\ref{subsec:affine_readouts},
such a map preserves the mixture coefficients of a given convex decomposition,
and any affine readout on the target space commutes with the same mixtures,
even when \(T\) is not invertible.
We thus extend our analysis to examine whether independently fitted models with potentially different embedding dimensions and metrics exhibit correspondence in mixture coefficients, relative score profiles, and archetype geometry.\footnote{Even under exact affine alignment, independently fitted AA solutions and regularized affine readouts need not correspond (Appendix~\ref{app:affine_transport_metric}).}

On a shared document set with \(K\) archetypes and \(M\) consistently ordered labels, \(A_j\in\mathbb R^{n\times K}\) and \(S_j(Z_j)\in\mathbb R^{K\times M}\) are comparable across embedding dimensions without estimating \(T\).
Let \(P\) be a permutation matrix aligning the archetype columns of \(A_2\) with those of \(A_1\).
By Eq.~\eqref{eq:readout_mixtures},
\begin{equation}
A_1 = A_2 P,\quad S_1(\hat X_1) = S_2(\hat X_2),\quad
\operatorname{rank}(A_1)=K
\;\Longrightarrow\;
S_1(Z_1) = P^\top S_2(Z_2).
\label{eq:cross_model_readout_identifiability}
\end{equation}
An analogous implication also holds when label-centered reconstruction scores agree up to a global positive scaling, consistent with comparing score vectors via Pearson correlation.

In our experiments, we estimate \(P\) solely from mixture coefficients and assess coefficient correspondence, matched-archetype score agreement, and cross-model transfer, using Pearson correlation to compare relative score profiles.
The transferred reconstruction \(A_1P^\top Z_2\) lies in \(C_{Z_2}\subseteq C_{X_2}\) row-wise and satisfies \(S_2(A_1P^\top Z_2)=A_1P^\top S_2(Z_2)\).
We also directly compare document-level reconstruction scores \(A_jS_j(Z_j)\) across models without requiring \(T\) or \(P\).
Finally, we assess the geometric correspondence of matched archetypes under a scaled orthogonal map \(T\) estimated via Procrustes alignment (Section~\ref{sec:method}), which preserves Euclidean geometry up to scale (Appendix~\ref{app:affine_transport_metric}).

\section{Method}
\label{sec:method}

\paragraph{Dataset and models.}
Each document in 20 Newsgroups \citep{lang1995newsweeder,twentynewsgroups} carries a single ground-truth label identifying one of 20 newsgroups. After stripping headers and auxiliary metadata and filtering by input length, we partitioned the corpus so that documents with identical preprocessed text never span different splits. We fitted archetypes on the training data (14,406 documents), selected the archetype count and cross-model matching on the validation data (1,801 documents), and evaluated the fixed settings on the test data (1,801 documents).
Our primary analysis covers four models---EmbeddingGemma 300M \citep{vera2025embeddinggemma}, EmbeddingGemma 2 \citep{vera2026embeddinggemma2}, Qwen3-Embedding-8B \citep{zhang2025qwen3embedding}, and Llama-Embed-Nemotron-8B \citep{babakhin2025nemotron}---and all six model pairs. Because OpenAI's text-embedding-3-large \citep{openai2024embeddings} exhibited run-to-run variation for identical documents, we excluded it from the primary analysis and report five-model results in the appendix.

\paragraph{Fitting the archetypes.}
To find \(K\) archetypes within the convex hull of the training embeddings without using labels or readout directions, we minimized the squared reconstruction error \(\tfrac12\|X_{\mathrm{train}}-A_{\mathrm{train}}BX_{\mathrm{train}}\|_F^2\) under simplex constraints via alternating optimization---updating the mixture coefficients \(A_{\mathrm{train}}\) and construction coefficients \(B\) in turn with the other fixed---to obtain archetypes \(Z=BX_{\mathrm{train}}\) and document-level mixture coefficients. 
We fitted each model independently across \(K\in\{4,8,16,32,64,128,256\}\).
Because the AA objective is non-convex with no general guarantee of global optimality, for each model and \(K\) we ran double-precision (FP64) optimization from three independent initializations followed by two perturbed restarts around the lowest-loss feasible solution. 
Rather than stopping when objective progress slowed, we progressively tightened inner-subproblem tolerances and iteration budgets and checked first-order stationarity under a fixed data-derived gradient scale (independent of residual magnitude) until every row of both \(A_{\mathrm{train}}\) and \(B\) simultaneously satisfied normalized Frank--Wolfe gap, projected-displacement, and simplex-feasibility criteria. Before adopting a single archetype set, we verified via additional alternating updates on the lowest-loss stationary candidate that further objective reduction was negligible. On the validation and test data, holding \(Z\) fixed, we obtained each document's mixture coefficients by solving \(\min_{a\in\Delta^{K-1}}\tfrac12\|x_i-aZ\|_2^2\) numerically.

After fitting, we selected \(K=128\) as the smallest candidate meeting two criteria across all four primary models: covering all 20 labels via the construction coefficients \(B\), and achieving at least 90\% of the \(K=256\) validation log-loss reduction from \(A\). 
In cross-model results, we also report \(K=256\) for stricter within-label rematching controls.

\paragraph{Readouts and within-model evaluation.}
For each model, we trained a 20-class linear classifier (multinomial logistic regression) on the original embeddings and labels of the training data. Taking its logits as the affine readout scores \(S\), 
we applied the same weights \(W\) and intercept \(b\) to \(X\), \(Z\), and \(AZ\). 
First, we compared test classification performance (Macro-F1) across the original embeddings \(X\), the reconstructions \(AZ\), and a single-archetype baseline using only each document's highest-coefficient archetype. 
To evaluate relative responses across all 20 labels, we computed the per-document Pearson correlation between the logit vectors of \(X\) and \(AZ\) on the test data.
For each archetype, we measured label selectivity via its maximum temperature-1 softmax probability, and compared its predicted label with the ground-truth label whose test documents had the largest mean mixture coefficient on that archetype. 
For each test document, we summed mixture coefficients separately for each predicted label. 
For each label pair, we averaged the coefficient sum assigned to the partner label over documents of each ground-truth label, then averaged the two directions. 
We correlated these values with Euclidean distances between training label centroids in the original embedding space.

\paragraph{Cross-model archetype matching.}
We found a one-to-one permutation \(P\) maximizing the sum of uncentered cosine similarities between validation mixture-coefficient columns \(A_{\mathrm{val}}\), and evaluated the Pearson correlation between matched test mixture-coefficient columns under this fixed \(P\).
Next, we fitted a scaled orthogonal Procrustes map \(T\) on the original training embeddings, mapping from the lower- to higher-dimensional space when dimensions differed.
After subtracting each model's training mean from its archetypes \(Z\) and mapping the source archetypes via \(T\), we measured the aligned direction cosine similarity of \(P\)-matched pairs.
Separately, we found the optimal one-to-one geometric matching \(P_T\) maximizing the sum of cosine similarities between the aligned archetype directions, and evaluated its agreement with \(P\).
Both metrics were evaluated overall and split at a validation mixture-coefficient cosine similarity of 0.5, computed prior to applying \(T\).

Applying each model's linear classifier to its archetypes, we then measured predicted-label agreement for \(P\)-matched pairs and compared the Pearson correlation between their logit vectors, which is invariant to per-input additive offsets and positive scaling.
We compared this correlation against a same-label rematching control formed by randomly rematching archetypes within target-model predicted-label groups.
Finally, on identical test documents, we compared logit vectors across models via Pearson correlation for \(X\) and \(AZ\), and evaluated cross-model transfer \(A_1 P^\top S_2(Z_2)\) in both directions per pair to predict the target model's original test logits.

Mathematical foundations and notation appear in Appendix~\ref{app:mathematical_foundations_of_finite_convex_representation}, full experimental and statistical protocols in Appendix~\ref{app:experimental_and_evaluation_details}, supplementary main results (including five-model comparisons) in Appendix~\ref{app:supplementary_results}, and alternative baselines, stability, and robustness checks in Appendix~\ref{app:additional_comparisons_and_robustness}.

\section{Results}
\label{sec:results}

\subsection{Label Information Retained in Finite Convex Approximations}
\label{subsec:within_model_results}

\begin{figure}[t]
  \centering
  \includegraphics[scale=1]{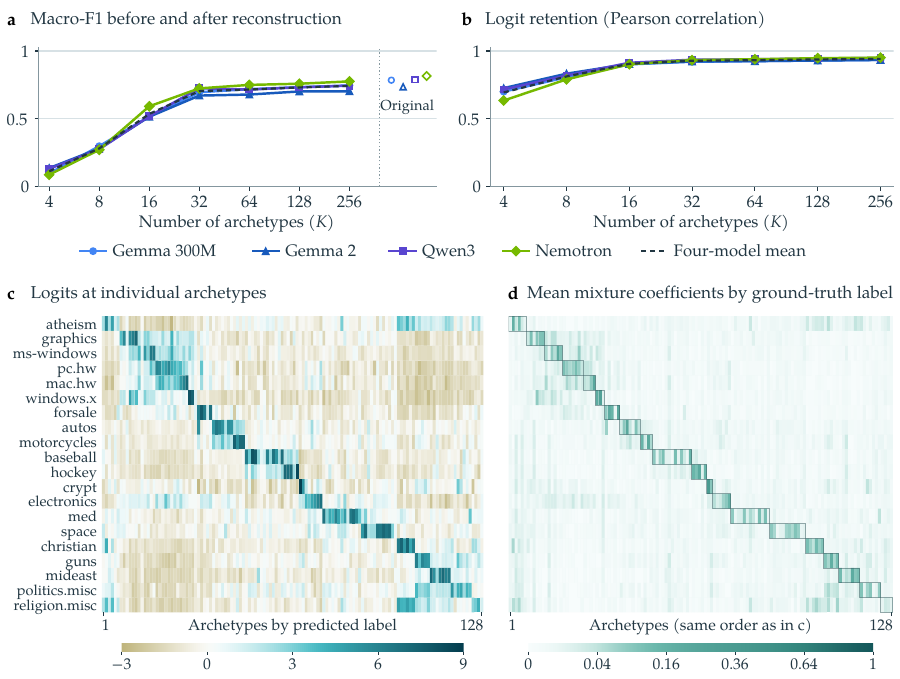}
  \caption[Classification performance, logit retention, and archetype selectivity]{\textbf{Classification performance, logit retention, and archetype selectivity.}
  (a,b)~Same 20-class linear classifier applied to original and reconstructed test embeddings (1,801 documents).
  (c,d)~EmbeddingGemma 300M (\(K=128\)). Both panels share the 128 archetype columns ordered by predicted label in (c); (d) uses a square-root color scale, with outlines marking where ground-truth and predicted labels match.}
  \label{fig:rq1_within_model}
\end{figure}

We first examined how much readout information was retained with far fewer archetypes than embedding dimensions (768 or 4,096). 
At \(K=32\), the Macro-F1 was 0.70 for \(AZ\), approaching the 0.78 of \(X\) as \(K\) increased on the test data (Figure~\ref{fig:rq1_within_model}\textup{a}).
Per-document Pearson correlation between the logit vectors of \(X\) and \(AZ\) likewise averaged 0.93 at \(K=32\) (Figure~\ref{fig:rq1_within_model}\textup{b}), 
preserving 84.7\% of all 190 pairwise logit-difference signs. 

At the selected \(K=128\), Macro-F1 averaged 0.73, logit correlation reached 0.94, and 85.1\% of test documents on average retained their original predicted label. 
For readout retention alone at \(K=128\), same-rank affine PCA without data-hull or simplex constraints surpassed AA (Macro-F1 0.76; logit correlation 0.99); under the same simplex constraints, however, both AA and \(k\)-means substantially outperformed random anchors.

Because the logits of \(AZ\) are convex combinations of the archetype logits by Eq.~\eqref{eq:readout_mixtures}, 
we next examined the linear classifier's outputs on the archetypes themselves. 
A single label stood out at many archetypes (Figure~\ref{fig:rq1_within_model}\textup{c}), 
with a median maximum temperature-1 softmax probability of 0.82 across all 512 archetypes of the four models. 
Ordering archetypes by predicted label and averaging mixture coefficients by ground-truth label revealed close overlap between high-logit entries and large mean mixture coefficients (Figure~\ref{fig:rq1_within_model}\textup{d}): an archetype's predicted label matched the ground-truth label with the largest mean mixture coefficient for 86.7\% (444/512) of archetypes overall, 
and 99.6\% (276/277) among those with maximum softmax probability \(\geq 0.8\). Thus, most archetypes were selective toward specific labels, 
and this selectivity aligned closely with their test mixture coefficients.

\begin{figure}[t]
  \centering
  \includegraphics[scale=1]{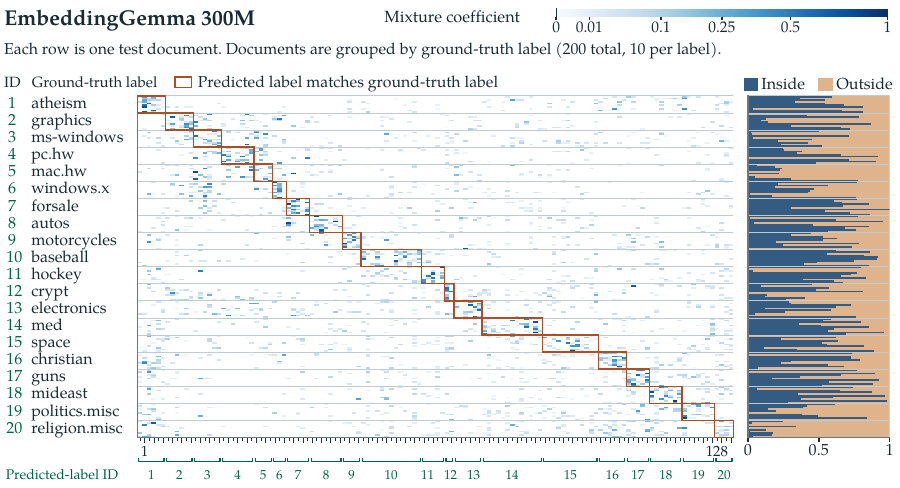}
  \caption[Document-level mixture coefficients]{\textbf{Document-level mixture coefficients (EmbeddingGemma 300M, \(K=128\)).}
  The heatmap shows mixture coefficients across the 128 archetypes for 200 test documents (10 per label); stacked bars on the right show coefficient sums of each document within and outside the boxes (matching ground-truth and predicted labels).}
  \label{fig:test_document_mixtures}
\end{figure}

Next, we examined the predicted-label composition of the archetypes approximating each test document (Figure~\ref{fig:test_document_mixtures}). Even among documents sharing a label, 
different documents placed large mixture coefficients on different archetypes.  
On average, mixture coefficients on archetypes predicting a document's ground-truth label summed to 0.50, far exceeding the 0.17 expected under a control reassigning predicted labels among archetypes with similar mean mixture coefficients. 
Across the four models, 99.1\% of test documents assigned positive mixture coefficients to archetypes predicting labels other than their ground-truth label, with these coefficients accounting for the remaining half of the mixture weight on average.
Representing each document solely by its highest-coefficient archetype also lowered Macro-F1 relative to \(AZ\) in all four models, from 0.73 to 0.64 on average.

Furthermore, these mixture-coefficient sums on archetypes predicting other labels were larger for label pairs with smaller Euclidean distances between training label centroids in the original embedding space, 
yielding a four-model mean Spearman correlation of \(-0.78\) across all 190 label pairs. 
This correlation remained substantial at \(-0.59\) after controlling for pairwise classifier confusion rates, 
whereas additionally controlling for the classifier's pairwise centered logits and softmax probabilities reduced it to \(-0.04\).
Cross-label archetype mixing therefore reflects inter-label structure shared by the original embedding geometry and continuous responses of the linear classifier rather than mere misclassification (details, controls, and alternative baselines: Appendices~\ref{app:rq1_results} and~\ref{app:alternative_points}).

\subsection{Cross-Model Correspondence of Finite Convex Representations}
\label{subsec:cross_model_atom_correspondence}
\begin{figure}[t]
  \centering
  \includegraphics[scale=1]{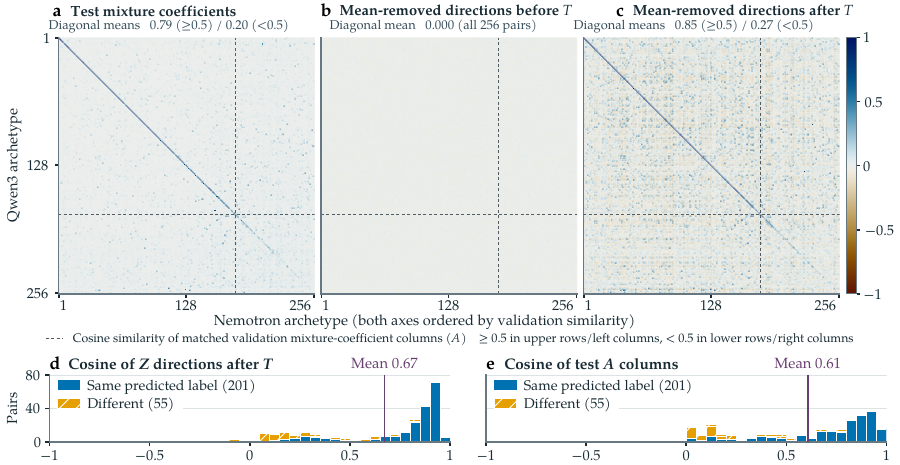}
  \caption[Cross-model correspondence of independently fitted archetypes]{\textbf{Cross-model correspondence of independently fitted archetypes (Qwen3-Embedding-8B and Llama-Embed-Nemotron-8B, \(K=256\)).}
  Archetypes are paired one-to-one by mixture coefficients on the shared validation split. (a)~Uncentered cosine similarities of test mixture-coefficient columns (1,801 documents); (b,c)~cosine similarities of training-mean-subtracted archetype directions before (b) and after (c) applying \(T\) to Qwen3; (d,e)~distributions of the 256 diagonal pairs from (c) and (a), respectively.}
  \label{fig:cross_model_atom_agreement}
\end{figure}

We first evaluated correspondence between independently fitted archetypes without labels or classifiers. 
Figure~\ref{fig:cross_model_atom_agreement}\textup{a} illustrates the validation-derived matching \(P\) for Qwen3 and Nemotron via uncentered cosine similarities between test mixture-coefficient columns of \(A\). 
Across the six primary model pairs, Pearson correlations between \(P\)-matched columns averaged 0.57 at \(K=128\) and 0.50 at \(K=256\), with shift- and scale-sensitive checks ruling out rescaling artifacts.
To test whether \(P\) also reflects geometric correspondence between the archetypes \(Z\) themselves, we compared \(P\)-matched archetype directions after coordinate alignment via \(T\) (Figure~\ref{fig:cross_model_atom_agreement}\textup{b,c}).
Aligned direction cosine similarity averaged 0.63 at \(K=128\) and 0.57 at \(K=256\) across the six model pairs, compared with near-zero similarity under random pairing.
Because independent fits need not yield a one-to-one counterpart for every archetype, 
we split pairs prior to \(T\) at a validation mixture-coefficient cosine similarity of 0.5 into high- and low-similarity subsets, with 65.6\% of pairs at \(K=128\) and 57.1\% at \(K=256\) in the high-similarity subset.
In the high-similarity subset, aligned direction cosine similarity reached 0.84 compared with 0.22 for pairs below 0.5 at \(K=128\), 
and 0.81 compared with 0.24 at \(K=256\), confirming strong directional alignment under \(T\).
Given this alignment, we further tested whether \(P\) captures a specific one-to-one correspondence rather than mere directional proximity by comparing \(P\) with the geometric matching \(P_T\): they agreed on 95.6\% of high-similarity pairs compared with 43.4\% of low-similarity pairs at \(K=128\), and 92.7\% compared with 34.0\% at \(K=256\).
These results show that matching from \(A\) alone identifies archetypes with similar directions under \(T\) and largely recovers the optimal one-to-one geometric correspondence in the high-similarity subset.
Thus, similarities in how archetypes contribute to document representations reflect specific geometric correspondence beyond directional proximity.

Building on the within-model logit retention shown in Section~\ref{subsec:within_model_results}, we next applied each model's linear classifier directly---without coordinate alignment \(T\)---to test whether archetypes matched solely via mixture coefficients share similar logit profiles across models at \(K=256\) (same pattern at \(K=128\)). 
In the Qwen3--Nemotron example (Figure~\ref{fig:cross_model_atom_agreement}\textup{d,e}), pairs sharing a predicted label (201/256) concentrated at high aligned-direction and test mixture-coefficient cosine similarity, whereas mismatched pairs (55) lay predominantly at low similarity. 
Across the six primary model pairs, predicted-label agreement reached 91.8\% and logit correlation reached 0.95 in the high-similarity subset, and 39.9\% and 0.55 in the low-similarity subset. 
Even when restricted to pairs sharing a predicted label (roughly 70\% overall), Pearson correlation between 20-label logit vectors averaged 0.92 under validation matching \(P\) versus 0.82 expected under random same-label rematching, with \(P\) exceeding the control in all six model pairs. 
This advantage persisted after excluding the shared predicted label (Appendix~\ref{app:conditioned_correspondence}), indicating shared relative logit structure beyond predicted-label agreement.

Finally, we compared logit vectors across models on identical test documents. Across the six model pairs, mean logit correlation was 0.92 on the original embeddings \(X\) versus 0.93 on reconstructions \(AZ\) at both \(K=128\) and \(K=256\), slightly exceeding \(X\) in all six pairs (whereas independently sampled random anchors dropped to 0.88 at \(K=128\), below \(X\)). Moreover, transferring one model's test mixture coefficients onto the other model's archetypes via \(P\) (\(A_1 P^\top S_2(Z_2)\)) preserved the target model's original logit information, reaching a Macro-F1 of 0.67 and a logit correlation of 0.86 with \(X_2\) at \(K=128\) and exceeding same-label rematching (0.61 and 0.78) in all 12 directed pairs. This advantage over same-label rematching persisted at \(K=256\) and after within-label mean subtraction, and high logit correlation also held after removing target intercepts (Appendices~\ref{app:cross_supplementary_results} and~\ref{app:alternative_points}).

\section{Discussion}
\label{sec:discussion}
\paragraph{Linearly readable information and convex geometry.}
LRH and its extensions characterize semantic concepts through linear directions and categorical polytopes \citep{park2024linear,park2025geometry}. Viewed through the commutativity of convex combinations and affine readouts, the fact that unsupervised convex approximations largely preserve relative classifier logit structure provides empirical evidence that linearly readable semantic information is closely coupled to the convex geometry of the embeddings, rather than residing solely in an arbitrary arrangement of readout directions.

\paragraph{Archetype selectivity and convex mixtures.}
In representations estimated solely from point-cloud geometry, individual archetypes were selective for specific labels, yet nearly every document was represented as a convex mixture that varied across archetypes even within a single label, spanned multiple predicted labels, and outperformed discrete assignment to a single archetype.
Moreover, mixture-coefficient sums on archetypes predicting other labels tracked training label-centroid distances and continuous classifier responses, indicating that multi-archetype mixing reflects continuous inter-label structure rather than boundary misclassifications alone. Although 20 Newsgroups labels partition a narrow set of categories and cannot capture every semantic aspect of a document with one label, this coexistence and correspondence suggest that convex structure captures semantic relations between documents that are difficult to represent via discrete clustering.

\paragraph{Cross-model correspondence.}
Across models, matching independently fitted archetypes by their mixture coefficients revealed geometric correspondence among strongly matched pairs and shared relative logit profiles beyond predicted-label agreement.
The similarities in mixture coefficients, aligned archetype directions, and relative logits were positively associated across matched pairs (Appendix~\ref{app:conditioned_correspondence}).
The coefficient-transfer results further show that this correspondence extends to the prediction of document-level relative logits.
Taken together, these findings suggest that the geometric organization of linearly readable information is partly shared across models.

We observed the correspondence between mixture coefficients and relative logits without using the alignment map \(T\) or requiring affine equivalence between the embedding spaces.
This suggests that aspects of representational organization analogous to the coordinate-invariant relations studied in linear identifiability \citep{roeder2021linear,marconato2025all} are shared across models fitted under their own metrics.
From the perspective of the Platonic Representation Hypothesis \citep{huh2024platonic}, the affine properties of convex combinations thus offer a basis for comparing and characterizing shared linearly readable structure without explicit coordinate alignment.

\paragraph{Limitations.}
Our primary analysis is restricted to linearly readable distinctions among 20 Newsgroups labels across four embedding models. Furthermore, our assessment of multi-seed AA stability and finite-sample matching variability remains limited in scope (Appendix~\ref{app:stability_and_splits}).

\section{Conclusion}
\label{sec:conclusion}

Finite convex mixtures of label-selective archetypes largely preserved linearly readable semantic information while capturing continuous inter-label structure. 
Across models, corresponding mixture coefficients were associated with aligned archetype geometry and shared relative logits, enabling cross-model logit prediction without coordinate alignment. 
These findings suggest that the geometric organization of linearly readable information can be characterized through finite convex representations of observed text embeddings and is partly shared across models. 
Finite convex representations thus offer a basis for comparing shared readout structure without establishing affine equivalence between embedding spaces.

\begin{ack}
This work was supported by JST, CREST msFAR2025001 (associated with Grant Number JPMJCR22P2), Japan, and JSPS KAKENHI Grant Number JP26K00005 (Grant-in-Aid for Transformative Research Areas (B)).
\end{ack}

\bibliography{references}


\appendix
\numberwithin{table}{section}
\setcounter{figure}{0}
\renewcommand{\thefigure}{S\arabic{figure}}
\renewcommand*{\theHfigure}{supp.\arabic{figure}}

\section{Mathematical Foundations and Notation}
\label{app:mathematical_foundations_of_finite_convex_representation}

\subsection{Notation}
\label{app:notation}

Throughout the main text and appendices, documents and archetypes are represented as row vectors. We write \(N\) for the number of training documents, \(n\) for the number of evaluated documents, \(d\) for the embedding dimension, \(K\) for the number of archetypes, and \(M\) for the number of readout labels (\(M=20\) in our experiments). Given training embeddings \(X_{\mathrm{train}}\in\mathbb{R}^{N\times d}\) and evaluated embeddings \(X\in\mathbb{R}^{n\times d}\), the construction coefficients \(B\in\mathbb{R}^{K\times N}\) define archetypes \(Z=BX_{\mathrm{train}}\), and the mixture coefficients \(A=(a_{ik})\in\mathbb{R}^{n\times K}\) yield reconstructions \(\hat X=AZ\), with convex hulls \(C_X=\operatorname{conv}(X_{\mathrm{train}})\) and \(C_Z=\operatorname{conv}(Z)\). For each model's linear classifier with weights \(W\) and intercept \(b\), we denote logits (pre-softmax outputs) by \(S\) and centered logits (subtracting the mean across labels for each input) by \(\widetilde S\). Section-specific notation (such as affine coordinate maps \(\Phi\), cross-model alignment maps \(T\), cross-model permutations \(P,P_T\), archetype label sets \(J_c\), and label-wise coefficient sums \(Q=(q_{ic})\)) is introduced where used.

\subsection{The Data Hull and Affine Constraints}
\label{app:data_hull_proof}
\begin{appxproposition}[Data-grounded affine constraints]\label{prop:data_grounded_affine_constraints}
For nonempty finite sets of training points and archetypes, \(C_Z\subseteq C_X\) is equivalent to the following implication holding for every scalar-valued affine function \(f\):
\begin{equation}
 \bigl[f(x_t^{\mathrm{train}})\geq0\ \ (t=1,\ldots,N)\bigr]
 \ \Longrightarrow\ \bigl[f(y)\geq0\ \ (\forall y\in C_Z)\bigr].
 \label{eq:affine_constraints_inclusion}
\end{equation}
\end{appxproposition}

Any affine function that is nonnegative on all points of the training data remains nonnegative on their convex combinations, so \(C_Z\subseteq C_X\) implies Eq.~\eqref{eq:affine_constraints_inclusion}. Conversely, suppose there exists \(z\in C_Z\setminus C_X\), and let \(p\) be the closest point to \(z\) in the compact convex hull \(C_X\). For any \(x\in C_X\), taking the right derivative at \(t=0\) of the squared distance between \(p+t(x-p)\) and \(z\) yields \(\langle p-z,x-p\rangle\geq0\). The affine function \(f(x)=\langle p-z,x-p\rangle\) is therefore nonnegative on all points in the training data, while \(f(z)=-\|p-z\|_2^2<0\), establishing the converse of Proposition~\ref{prop:data_grounded_affine_constraints}.

In archetypal analysis, the construction coefficients \(B\) and mixture coefficients \(A\) in Eq.~\eqref{eq:aa_factorization} satisfy
\begin{equation}
 B\geq0,\quad B\mathbf1_N=\mathbf1_K,\qquad
 A\geq0,\quad A\mathbf1_K=\mathbf1_n.
 \label{eq:simplex_constraints}
\end{equation}
Hence each archetype is a convex combination of the training data, each document reconstruction is a convex combination of the archetypes, and \(\hat x_i=a_iZ=(a_iB)X_{\mathrm{train}}\in C_Z\subseteq C_X\).

For fixed \(Z\), the Euclidean projection \(\hat x_i\) of each document \(x_i\) onto the nonempty closed convex hull \(C_Z\) is unique. Every point in \(C_Z\) has unique mixture coefficients if and only if the archetypes are affinely independent, equivalently \(\operatorname{rank}([Z,\mathbf1_K])=K\), which requires \(K\leq d+1\). Across all five models (including OpenAI) at \(K=128,256\) (10 archetype sets), the augmented matrix \([Z,\mathbf1_K]\) had full numerical rank \(K\) under threshold \(\max(K,d+1)\,\epsilon_{64}\,\sigma_{\max}\) (smallest singular value \(\sigma_{\min}=0.0805\)--\(0.2134\); condition number \(\kappa_2=57.3\)--\(249.7\)), so every archetype is a vertex of its fitted inner simplex \(C_Z\). For points of exact unit norm, any nontrivial convex combination of distinct points lies strictly inside the unit sphere and is therefore not an exposed vertex of \(C_X\). In the stored training embeddings of the four primary models, deviations from unit norm were at most \(1.3\times 10^{-7}\) on EmbeddingGemma 300M, Qwen3, and Nemotron, and up to \(4.5\times 10^{-3}\) on EmbeddingGemma 2 (computed in BF16). Evaluating exposed vertices of \(C_X\) directly in the stored coordinates, archetypes coinciding with an exposed vertex (concentrated on a single training point at distance 0, matching \(\max_t B_{kt}\geq 0.99\)) numbered 54/512 (10.5\%; Nemotron 0, Qwen3 2, EmbeddingGemma 2 24, EmbeddingGemma 300M 28) at \(K=128\) and 185/1,024 (18.1\%) at \(K=256\). At \(K=128\), per-model median archetype norms \(\|z_k\|_2\) lay in 0.704--0.896 (median effective support \(1/\sum_t B_{kt}^2\) of 10.7--20.6 training documents), and at least 14,320/14,406 training points were linearly separated from \(C_Z\) across all 10 archetype sets (\(C_Z\subsetneq C_X\)). We therefore distinguish vertices of the fitted inner simplex \(C_Z\) from exposed vertices of the training convex hull \(C_X\).

\subsection{Affine Transport and the Metric Used in Fitting}
\label{app:affine_transport_metric}
Consider an affine map acting on row vectors as \(\Phi(x)=xL+t\). For \(a\in\Delta^{K-1}\), since \(a\mathbf1_K=1\),
\begin{equation}
 \Phi(aZ)=(aZ)L+t=a(ZL+\mathbf1_K t)=a\Phi(Z).
 \label{eq:affine_mixture_transport}
\end{equation}
Applying \(\Phi\) row-wise gives \(\Phi(AZ)=A\Phi(Z)\) across documents. The same identity holds for archetypes formed as convex combinations of the training data when the rows of \(B\) are held fixed.

If we transport the archetypes to \(\Phi(Z)\) and then estimate the mixture coefficients of an evaluation document anew, the projection is obtained by solving
\[
 \min_{a\in\Delta^{K-1}}\tfrac12\|\Phi(x_i)-a\Phi(Z)\|_2^2
 =\min_{a\in\Delta^{K-1}}\tfrac12\|(x_i-aZ)L\|_2^2 .
\]
An L2-normalized document, for example, lies on the unit sphere and may lie outside \(C_Z\). For an exterior point, a general invertible affine map can change the optimal coefficients because \(LL^\top\) reweights residual directions. Under a similarity transformation \(LL^\top=\alpha^2 I\) with \(\alpha>0\), every squared distance scales by \(\alpha^2\), so the set of minimizing coefficients is unchanged.

For an invertible affine map \(\Phi(x)=xL+t\), the affine readout \(S'(y)=yW'+b'^\top\) on the transformed space with \(W'=L^{-1}W\) and \(b'^\top=b^\top-tL^{-1}W\) (equivalently, \(S'=S\circ \Phi^{-1}\)) uniquely satisfies \(S'(\Phi(x))=S(x)\) for all \(x\in\mathbb R^d\), yielding \(S'(\Phi(\hat X))=AS'(\Phi(Z))=AS(Z)\) and preserving both scores and decision regions at corresponding points (with decision regions and centered-logit directions---equivalently, Pearson correlations between logit vectors---invariant under a global positive scaling and per-input label-shared offsets). On the other hand, letting \(R=X_{\mathrm{train}}-A_{\mathrm{train}}BX_{\mathrm{train}}\) denote the training reconstruction residual for fixed \(A_{\mathrm{train}}\) and \(B\), the transformed residual is \(RL\) with squared Frobenius norm \(\operatorname{tr}(RLL^\top R^\top)\). When \(LL^\top=\alpha^2 I\) with \(\alpha>0\), the objective scales uniformly across all feasible solutions. Under a general invertible linear transformation, however, directional weights change, so refitting archetypes after transformation need not recover the transported archetypes of the original solution. Likewise, for an L2-regularized linear classifier, general transformations with \(LL^\top\neq I\) alter the penalty \(\|L^{-1}W\|_F^2\), so an independently refitted classifier need not coincide with \(S'\). In our cross-model experiments, we use each model's own archetypes and affine readout, and separately fit a coordinate-alignment map \(T\) on the original embeddings of the training data to compare the vector directions of matched archetypes (Appendix~\ref{app:method_archetype_correspondence_based_on_document_usage}).

Moreover, right-multiplying Eq.~\eqref{eq:readout_mixtures} by the centering matrix \(H=I_M-\tfrac{1}{M}\mathbf 1_M\mathbf 1_M^\top\) yields the same identity for centered logits, \(\widetilde S(\hat X)=S(\hat X)H=A\widetilde S(Z)\). 
Consequently, if two models satisfy \(A_1=A_2 P\), \(\widetilde S_2(\hat X_2)=\gamma\widetilde S_1(\hat X_1)\) (\(\gamma>0\)), and \(\operatorname{rank}(A_1)=K\) (equivalently \(\operatorname{rank}(A_2)=K\), since \(P\) is invertible) on a shared document set, then \(A_1\widetilde S_1(Z_1)=\gamma^{-1}A_2\widetilde S_2(Z_2)=\gamma^{-1}A_1 P^\top\widetilde S_2(Z_2)\) implies \(\widetilde S_1(Z_1)=\gamma^{-1}P^\top\widetilde S_2(Z_2)\) (Eq.~\eqref{eq:cross_model_readout_identifiability}; equivalently \(\widetilde S_2(Z_2)=\gamma P\widetilde S_1(Z_1)\)), so matched archetypes agree in centered-logit cosine similarity (equivalently, Pearson correlation between logit vectors). 
Across the four primary models (as well as all five models including OpenAI) at \(K=128,256\), the stored mixture-coefficient matrices \(A\) had full numerical rank \(K\) in all training, validation, and test splits (with smallest singular values at least 0.36 at \(K=128\) and 0.11 at \(K=256\)).

In the approximate setting, writing \(U_j=\widetilde S_j(Z_j)\), \(D_j=A_j U_j\), \(E_A=A_1-A_2 P\), and \(E_D=D_2-\gamma D_1\) (\(\gamma>0\)), full column rank \(\operatorname{rank}(A_2)=K\) gives the exact residual identity and Frobenius perturbation bound
\begin{equation}
 U_2-\gamma P U_1 = A_2^\dagger(E_D+\gamma E_A U_1),\qquad
 \|U_2-\gamma P U_1\|_F \leq \frac{\|E_D\|_F+\gamma\|E_A\|_F\|U_1\|_2}{\sigma_{\min}(A_2)}.
 \label{eq:cross_model_residual_identity}
\end{equation}
Because per-document logit correlation permits arbitrary row-specific positive scaling and columnwise Pearson correlation is invariant to column shifts and positive rescaling, neither metric implies approximate archetype agreement via Eq.~\eqref{eq:cross_model_readout_identifiability}. Fitting a single global scalar \(\hat\gamma>0\) on validation reconstructions to minimize \(\|D_{2,\mathrm{val}}-\gamma D_{1,\mathrm{val}}\|_F^2\) and evaluating on test data across both directions of the six primary model pairs (12 directed pairs) yielded mean relative residuals \(\|E_D\|_F/\|D_2\|_F=0.315\) (\(K=128\)) and \(0.313\) (\(K=256\)), alongside \(\|E_A\|_F/\|A_2\|_F=0.797\) and \(0.817\) (per-document centered-logit norm ratio CV \(0.191\) and \(0.187\)). Averaged across the 12 directed pairs, the upper bound in Eq.~\eqref{eq:cross_model_residual_identity}, normalized by \(\|U_2\|_F\), was \(26.0\) at \(K=128\) and \(67.1\) at \(K=256\). By contrast, the observed relative archetype centered-logit error \(\|U_2-\hat\gamma P U_1\|_F/\|U_2\|_F\) averaged \(0.571\) (\(K=128\)) and \(0.579\) (\(K=256\)) overall, falling to \(0.273\) and \(0.300\) in the validation-similarity \(\geq 0.5\) subset (versus \(0.995\) and \(0.892\) below \(0.5\)). Eq.~\eqref{eq:cross_model_readout_identifiability} thus motivates the empirical comparison in the exact limit rather than providing a tight deductive bound in the approximate setting. The forward transfer residual \(A_1 P^\top U_2 - A_2 U_2 = E_A P^\top U_2\) avoids inverse amplification by \(A_2^\dagger\).
Appendix~\ref{app:cross_decoding_transfer} evaluates the resulting transfer using classification performance and logit agreement.

\section{Experimental Setup, Evaluation Protocols, and Statistical Procedures}
\label{app:experimental_and_evaluation_details}
\label{app:data_and_experimental_details}

This appendix details the 20 Newsgroups dataset used in Section~\ref{sec:method}, the archetypes and affine readouts evaluated, the aggregation units, statistical procedures, and summary conditions for all figures and tables.

\subsection{Dataset, Preprocessing, and Embedding Models}
\label{app:method_data_and_experimental_details}

\subsubsection{Dataset and splits}
\label{app:method_dataset_and_preprocessing}
\label{app:dataset_and_preprocessing}

From the 18,846 documents of the 20 Newsgroups \texttt{bydate} version \citep{lang1995newsweeder,twentynewsgroups,sklearn20ng} (11,314 official training and 7,532 official test documents), we removed headers, footers, and quotes in that order. Excluding 515 documents that became whitespace-only and 323 documents exceeding 2,048 tokens under EmbeddingGemma 300M (including its document prefix and start/end tokens) left 18,008 documents.

Using the newsgroup as the ground-truth label, we split the corpus into training, validation, and test data in approximately an 80:10:10 ratio per label (14,406 training, 1,801 validation, and 1,801 test documents total; per-label counts 477--775 for training, 60--96 for validation, and 60--97 for test). We adopted a label-stratified 80:10:10 three-way split rather than the official approximately 60:40 chronological \texttt{bydate} boundary to provide a dedicated validation split for archetype-count selection and cross-model matching while retaining balanced per-label training coverage across all 20 labels. For 60 duplicate groups (127 documents) whose preprocessed bodies matched exactly after stripping leading and trailing whitespace, all documents in each group were assigned to the same split. Post-hoc audits excluding cross-split normalized-subject threads and body/embedding near-duplicates in both the test and validation splits are reported in Appendix~\ref{app:split_leakage_and_cluster_bootstrap}. All models used the same splits.

\subsubsection{Embedding models and input specifications}
\label{app:method_embedding_models}
\label{app:embedding_models}

Table~\ref{tab:app_embedding_models} summarizes the input limits and output specifications of each encoder. The technical reports, model cards, and release documentation for the five models are EmbeddingGemma 300M \citep{vera2025embeddinggemma,embeddinggemma}, EmbeddingGemma 2 \citep{vera2026embeddinggemma2,embeddinggemma2}, Qwen3-Embedding-8B \citep{zhang2025qwen3embedding,qwen3_embedding_8b}, Llama-Embed-Nemotron-8B \citep{babakhin2025nemotron,llama_embed_nemotron_8b}, and OpenAI text-embedding-3-large \citep{openai2024embeddings}. For the two Gemma models, we prepended \texttt{title: none \textbar{} text:} followed by a space to each document body; the other three models received the body text alone.

For the four primary models, document vectors were L2-normalized. EmbeddingGemma 300M applied mean pooling followed by bias-free linear projections (\(768\to3{,}072\to768\)), internal normalization, and FP32 L2 normalization. Nemotron used a bidirectional encoder. OpenAI outputs were stored in FP32 without re-normalizing the returned vectors; across two repeated queries of the same 32 documents, the minimum cosine similarity was 0.999945 and the maximum relative L2 difference was 0.0105. Because of this output variation, OpenAI was excluded from the primary analysis, and five-model (10-pair) results including it are reported alongside the primary results in the appendices.

\begin{table}[htbp]
\centering\footnotesize
\caption{Embedding dimension, pooling, input token limit, and numeric precision. The 2,048-token inclusion filter was shared across all models. For OpenAI, vectors returned by the API were used directly.}
\label{tab:app_embedding_models}
\setlength{\tabcolsep}{0pt}
  \begin{tabular*}{\textwidth}{@{\extracolsep{\fill}}lrlrl@{}}
\toprule
Model & Dim & Pooling & Max tokens & Precision \\
\midrule
EmbeddingGemma 300M & 768 & Mean & 2,048 & FP32 \\
EmbeddingGemma 2 & 768 & Mean & 8,192 & BF16 \\
Qwen3-Embedding-8B & 4,096 & Last valid token & 32,768 & FP32 \\
Llama-Embed-Nemotron-8B & 4,096 & Mean & 32,768 & FP32 \\
OpenAI text-embedding-3-large & 3,072 & API output & 8,192 & --- \\
\bottomrule
\end{tabular*}
\end{table}

\subsection{Archetypal Analysis Optimization, Archetype Count Selection, and Baselines}
\label{app:aa_optimization_and_comparisons}

\subsubsection{AA objective, optimization, and evaluation mixture coefficients}
\label{app:method_archetypal_analysis_optimization}
\label{app:archetypal_analysis_optimization}

On the embeddings of the training data, we minimized the simplex-constrained squared reconstruction objective
\[
 \min_{A_{\mathrm{train}},B}\ \tfrac12\|X_{\mathrm{train}}-A_{\mathrm{train}}BX_{\mathrm{train}}\|_F^2,
 \qquad (A_{\mathrm{train}})_{i:}\in\Delta^{K-1},\quad B_{k:}\in\Delta^{N-1}.
\]
Embeddings for the four primary models were computed in FP32 or BF16 (Table~\ref{tab:app_embedding_models}; EmbeddingGemma 2 computed in BF16 and saved outputs in FP32). All five models' stored training matrices were saved in FP32 and cast to FP64 for optimization, centered by subtracting the training mean, and uniformly scaled by the maximum absolute entry after centering. Because rows sum to one, these transformations scale the original-coordinate objective by a constant factor; archetypes \(Z=BX_{\mathrm{train}}\) were formed in original coordinates.

For each model and \(K\), we used a single random seed (0) to run three independent farthest-point initializations followed by two perturbed restarts. Initial \(A\) was uniform across rows, while each row of initial \(B\) was a unit vector pointing to a training document: the first document was sampled randomly, and each subsequent document maximized the minimum squared distance to the already selected set (breaking ties by smallest row index). Each perturbation retained 90\% of each row of the best feasible solution found so far and mixed in 10\% of a uniformly sampled simplex vertex.

We first updated \(A\) with \(B\) fixed and then alternated updating \(B\) and \(A\). Each block used spectral projected gradient \citep{birgin2000spg} with Euclidean projection onto the row simplex \citep{wang2013simplex} and exact line search on the quadratic objective, up to 20,000 outer iterations per run. Rather than stopping when objective decrease slowed, from outer iteration 5 onward three consecutive outer steps with relative objective reduction at most \(10^{-5}\) triggered progressive refinement of the inner subproblems across three stages with iteration caps of 300, 600, and 1,200 and tolerances of \(10^{-6},10^{-7},10^{-8}\). Letting \(Y\in\mathbb{R}^{N\times d}\) denote the centered and scaled training matrix, \(Z_Y=BY\), and \(R=A_{\mathrm{train}}Z_Y-Y\), the block gradients are \(G_A=RZ_Y^\top\) and \(G_B=(A_{\mathrm{train}}^\top R)Y^\top\). With \(s=\|Y\|_F^2/(Nd)\), we fixed the data-derived gradient scales independently of residual magnitude at \(S_A=s\) and \(S_B=Ns\). For each row \(w\) and corresponding gradient row \(G\) of either block, the normalized Frank--Wolfe gap \citep{frank1956algorithm} and L1 projected displacement were defined as
\[
 \operatorname{FW}(w,G;S)=\sum_j w_j\!\left(\frac{G_j}{S}-\min_\ell\frac{G_\ell}{S}\right),\qquad
 \operatorname{PD}_1(w,G;\eta)=\bigl\|\Pi_{\Delta}(w-\eta G)-w\bigr\|_1,
\]
with step sizes \(\eta_A=1/\|Z_Y\|_2^2\) and \(\eta_B=1/(\|A_{\mathrm{train}}\|_2^2 L_Y)\), where \(L_Y\) is the largest eigenvalue of the smaller Gram matrix of \(Y\) (using \(\eta=1\) if the denominator is nonpositive). Stationarity and feasibility required \(0\leq\operatorname{FW}\leq 10^{-6}\) and \(\operatorname{PD}_1\leq 10^{-6}\) across all rows of both blocks, finite nonnegative entries on both current and projected iterates, and row-sum error \(\leq 10^{-8}\).

When doubling the archetype count, the procedure included a safety fallback: if the lowest loss found by independent search at \(K\) strictly exceeded that of the solution adopted at \(K/2\), it embedded the \(K/2\) solution as a feasible starting point at \(K\) and continued optimization (appending \(K/2\) zero columns to \(A_{K/2}\) and duplicating the first row of \(B_{K/2}\) \(K/2\) times to preserve the initial reconstruction). Auditing the search logs across all 35 model-by-\(K\) conditions (5 conditions at \(K=4\) without a predecessor and 30 conditions with \(K/2\) predecessors) confirmed that this fallback triggered in 0 of 35 conditions; all 35 adopted solutions were therefore obtained independently at each \(K\). Moreover, all 175 optimization trials (5 trials \(\times\) 35 conditions) satisfied the stationarity criteria, with pre-polish objective spreads (\(\max-\min\) of original-coordinate \(\tfrac12\|A(BX)-X\|_F^2\) across the five trials) ranging from \(1.82\times10^{-11}\) to 19.94 across the 35 conditions---at most 0.64\% of each condition's minimum objective. For each condition, we selected a stationary solution attaining the lowest observed loss within numerical tolerance and ran 100 additional alternating updates, requiring the resulting loss decrease (divided by half the centered sum of squares of the training embeddings) to be at most \(10^{-6}\) and continuing optimization as needed. Because each search archived coefficient matrices only for its lowest-loss feasible and stationary solutions, final matrices were not saved for all five starting points. We adopted one archetype set per condition; search and additional updates at seed 0 totaled 180.5 GPU hours across the 35 model-by-\(K\) combinations.

On the validation data and test data, we applied the same training centering and scaling, held the archetypes fixed, and solved \(\min_{a\in\Delta^{K-1}}\|x-aZ\|_2^2\) per document using FP64 projected gradient descent from a uniform initialization (up to 20,000 iterations under the same stationarity and row-sum tolerances above).

\subsubsection{Archetype count selection criteria}
\label{app:method_dictionary_size_and_group_resolution}
\label{app:dictionary_size_and_group_resolution}

After fitting archetypes for each \(K\), we selected \(K=128\) using training and validation labels. Writing \(y_i\) for the ground-truth label of document \(i\) and \(Y_{\mathrm{train}}\) for the one-hot matrix of training labels, each row of \(BY_{\mathrm{train}}\) sums an archetype's construction coefficients over training documents by label. The first criterion required that the label attaining the maximum sum in each row cover all 20 labels across the archetype set. The second criterion used document mixture coefficients \(A\): smoothing with one pseudo-document weighted by the training label proportions \(\pi_c\) yielded conditional label probabilities, from which we computed the mixture-averaged component conditional log-loss \(\bar\ell\) and relative loss reduction \(g_K\) against the empirical validation label entropy \(H_{\mathrm{val}}(Y)\) (2.9901 nat):
\[\begin{aligned}
p_{\mathrm{train}}(c\mid k)&=\frac{\sum_{i\in\mathrm{train}:y_i=c}a_{ik}+\pi_c}{\sum_{i\in\mathrm{train}}a_{ik}+1},\\[2pt]\ell_i&=-\sum_k a_{ik}\log p_{\mathrm{train}}(y_i\mid k),\qquad g_K=1-\frac{\bar\ell}{H_{\mathrm{val}}(Y)}.
\end{aligned}\]
Note that \(\ell_i\) is the expected conditional log-loss of a randomized single-archetype predictor and forms a Jensen upper bound on the mixture negative log-likelihood \(\ell_i^{\mathrm{mix}}=-\log\sum_k a_{ik}p_{\mathrm{train}}(y_i\mid k)\), exceeding \(\ell_i^{\mathrm{mix}}\) by \(D_{\mathrm{KL}}(a_i\|r_i)\geq 0\) with \(r_{ik}=a_{ik}p_{\mathrm{train}}(y_i\mid k)/\sum_j a_{ij}p_{\mathrm{train}}(y_i\mid j)\).
For the four primary models and the six smaller candidates (24 contrasts), we computed one-sided simultaneous 95\% lower bounds on \(g_K-0.9g_{256}\) and selected the smallest common candidate (\(K=128\)) at which each model covered all 20 labels and had a nonnegative lower bound. As an additional check, we computed simultaneous bounds across all five models including OpenAI (30 contrasts) and verified whether OpenAI also met both criteria at the selected count. As robustness checks, we repeated the same selection procedure using \(\ell_i^{\mathrm{mix}}\) and using the training-prior validation cross-entropy denominator (also 2.9901 nat to four decimal places; Appendix~\ref{app:k_selection_results}). The \(K=256\) archetypes were fitted prior to selection as the reference level for \(g_{256}\) and retained alongside \(K=128\) as a higher-capacity evaluation condition; after selection, all settings were held fixed for evaluation on the test data.

\subsubsection{Alternative points, low-rank approximation, and local stability}
\label{app:method_alternative_points}

For EmbeddingGemma 300M at \(K=16,32\), we held one set each of AA archetypes, \(k\)-means centroids, and randomly sampled training embeddings fixed, and estimated test mixture coefficients under the same simplex constraint. For affine principal component analysis (PCA), the mean and principal components were fitted strictly on the training data; matching the maximum affine-hull dimension \(K-1\) of \(K\) points, each mean-subtracted test document was orthogonally projected onto the top 15 or 31 principal components and the mean was added back, without nonnegativity or sum-to-one constraints on component coefficients. At the primary operating scale \(K=128\), we extended these baselines to all four primary models (within each model and across all six model pairs). Specifically, \(k\)-means centroids were fitted on FP64 training embeddings using \(k\)-means++ initialization and Lloyd updates (20 independent restarts, seeds 0--19, up to 300 iterations each, retaining the lowest-inertia solution; all runs converged in 24--77 iterations), and affine PCA projected onto the top 127 eigenvectors of the centered training Gram matrix. Random anchors were evaluated in two variants: a shared-document anchor set using the same 128 randomly chosen training documents across models (seed 0), and model-independent random anchor sets drawn with distinct streams per model. All convex baselines used the same FP64 simplex projection on validation and test embeddings (with the tolerances of Appendix~\ref{app:method_archetypal_analysis_optimization}), the same linear classifier trained on the original training embeddings, and the same cross-model validation matching and Procrustes evaluation pipeline (Appendix~\ref{app:method_cross_model_evaluation}).

For EmbeddingGemma 300M at \(K=4\), we compared two perturbed candidates from one search lineage against the adopted solution. For each candidate pair, we matched the four archetypes one-to-one by mixture-coefficient cosine similarity over 10,000 shared training documents and compared archetype predicted labels and test mixture-coefficient correlations.

We also ran independent searches from seeds 0 and 1 on the same training documents using the same CPU implementation. We fixed the matching that maximized the sum of mixture-coefficient column cosines over 10,000 training documents, then compared the positions and classifier responses of the matched archetypes and their mixture coefficients on test documents (Appendix~\ref{app:local_stability}).

\subsection{Affine Readouts and Within-Model Evaluation Metrics}
\label{app:readouts_and_group_formation}
\label{app:method_within_model_evaluation}
\label{app:within_model_evaluation}

\subsubsection{Linear classifier and centered logits}
\label{app:method_fixed_affine_readouts}
\label{app:fixed_affine_readouts}
\label{app:confirmation_methods}

Document labels \(y_i\) correspond to the 20 newsgroups. On each model's \(X_{\mathrm{train}}\) and training labels, we trained one multinomial logistic regression classifier (L2 regularization, \(C=1\), intercept included, L-BFGS, tolerance \(10^{-4}\), up to 500 iterations, unstandardized features, equal weights across labels).

From the 20 logits (pre-softmax outputs) of the affine readout \(S_m(x)=xW_m+b_m^\top\), we obtained predicted labels and label orderings. We define pairwise logit differences \(f_{cd}(x)=S_{m,c}(x)-S_{m,d}(x)\) and centered logits \(\widetilde S_m(x)\) by subtracting the mean across the 20 labels for each input. Each model's logit scale \(r_m\) is the RMS of all entries of \(\widetilde S_m\) across the original training data. Because \(S_m\) is affine and \(\sum_k a_k=1\), \(S_m(aZ)=\sum_k a_k S_m(z_k)\). At each archetype, the maximum temperature-1 softmax probability over the 20 logits serves as an uncalibrated measure of how sharply a single label dominates. The classifiers trained on \(A\) and \(Q\) in Appendix~\ref{app:rq1_named_group_mass} were fitted separately on those features with the same hyperparameters.

For each document, we computed the Pearson correlation between the logit vectors of the original and reconstructed embeddings (equivalently, the cosine similarity of their centered logits) and averaged these correlations across documents. Centered-logit RMSE was computed over each model's \(1{,}801\times20\) entries, divided by the training centered-logit RMS \(r_m\), and then averaged equally across models. On the same scale, the RMSE over all 190 pairwise logit differences equals \(\sqrt{40/19}\) times the centered-logit RMSE by the identity \(\sum_{c<j}(d_c-d_j)^2=20\sum_c d_c^2\) for centered errors \(d\), so both measure the same error.

\subsubsection{Retention under reconstruction, archetype selectivity, label coefficient sums, and mixture-based prediction}
\label{app:method_fidelity_of_semantic_relations}
\label{app:fidelity_of_semantic_relations}
\label{app:method_topic_named_groups_and_mixture_organization}
\label{app:topic_named_groups_and_mixture_organization}
\label{app:semantic_selectivity_of_archetypes}

We applied the same linear classifier \(S_m\) to \(x_i\) and \(a_iZ\) for every document in the test data. Predicted-label agreement is the fraction of the 1,801 test documents for which \(x_i\) and \(a_iZ\) yield the same predicted label (breaking exact ties alphabetically by newsgroup name). Macro-F1 is the unweighted mean of the 20 per-label F1 scores against ground-truth labels.

For logit orderings, we computed the sign \(\in\{-1,0,+1\}\) of each pairwise logit difference for \(c<d\). Pairwise sign retention has denominator \(1{,}801\times190=342{,}190\) comparisons per model, while full-order agreement requires matching all 190 signs within a document (denominator 1,801). Across all 35 conditions, logit differences with magnitude at most \(10^{-8} r_m\) never occurred for original embeddings and occurred once for reconstructions.

We compared each archetype's predicted label \(o_k=\arg\max_c S_c(z_k)\) against the ground-truth label of the test document group with the largest mean mixture coefficient \(\bar a_{ck}=n_c^{-1}\sum_{i\in\mathrm{test}:y_i=c}a_{ik}\), counting archetypes with \(o_k=\arg\max_c\bar a_{ck}\). At \(K=128\), we aggregated matched and total archetype counts across models within intervals of maximum softmax probability.

Writing \(J_c=\{k:o_k=c\}\) for the archetypes predicting label \(c\), we set \(q_{ic}=\sum_{k\in J_c}a_{ik}\) (zero if \(J_c=\emptyset\)), directly computing the matching sum \(q_{i,y_i}\) and the sum over archetypes predicting other labels. We counted documents with positive sums on at least two labels, and documents whose mixture coefficients fell entirely on archetypes predicting their ground-truth label (sum over other labels strictly \(0\), or \(\leq 10^{-10}\)), averaging both equally across documents and equally across labels. At thresholds 0.5 and 0.9, archetypes below the maximum-softmax threshold were omitted from \(q_{ic}\) without renormalizing the remaining 20 entries.

To predict document ground-truth labels on the test data, we compared Macro-F1 across four methods (Figure~\ref{fig:within_voting_thresholds}\textup{a}): single-archetype prediction (selecting the predicted label of the archetype with largest mixture coefficient), max-coefficient-sum prediction (selecting the predicted label with the largest coefficient sum in \(Q\)), and linear classifiers trained separately on \(Q\) or \(A\). All archetypes received predicted labels; documents were marked unassigned whenever multiple candidates fell within \(10^{-12}\) of the maximum, as well as under max-coefficient-sum prediction whenever the total sum was \(\leq 10^{-12}\) (unassigned documents remained in the recall denominator). In the 999 reassignment controls, ties picked the first maximum. 
For auxiliary metrics, we computed normalized mutual information (NMI) between the ground-truth document labels \(y_i\) and the indices of the archetypes with the largest mixture coefficients, \(k_i^*=\arg\max_k a_{ik}\), normalizing the mutual information by the arithmetic mean of the two entropies.
Coefficient-sum AUROC was the mean of the 20 one-vs-rest AUROCs computed using \(q_{ic}\).
\subsubsection{Label centroid distances and cross-label mixture-coefficient sums}
\label{app:method_relational_geometry_of_topic_populations}
\label{app:relational_geometry_of_topic_populations}

Let \(\mu_c\) be the centroid of the original embeddings \(X\) of training documents with label \(c\), and let \(\bar q_c\) be the mean of \(q_i\) over test documents with label \(c\). For each pair of labels \(c,d\), we computed the Euclidean centroid distance \(D^X_{cd}\) and the symmetrized cross-label mixture-coefficient sum \(U_{cd}\):
\[
D^X_{cd}=\|\mu_c-\mu_d\|_2,\qquad U_{cd}=\tfrac12(\bar q_{c,d}+\bar q_{d,c}).
\]
In Appendix~\ref{app:rq1_distance_mass}, we computed Spearman correlations across the 190 label pairs (\(c<d\)) within each model at \(K=128\) and averaged equally across the four primary models (average ranks for ties; constant vectors treated as missing; validation data unused). All three classifier-response covariates were computed on original test embeddings \(X\) and symmetrized as \(\tfrac12(M_{cd}+M_{dc})\) using per-label test averages \(\langle\cdot\rangle_c\): confusion rate \(F_{cd}=\langle\mathbf{1}[\arg\max_\ell S_\ell(x_i)=d]\rangle_c\), mean centered logit on the partner label \(G_{cd}=\langle\widetilde S_d(x_i)\rangle_c\), and mean temperature-1 softmax probability on the partner label \(P^{\mathrm{soft}}_{cd}=\langle\operatorname{softmax}(S(x_i))_d\rangle_c\). The four-covariate condition in Figure~\ref{fig:centroid_distance}\textup{b} adjusted for three pair-averaged (\(\tfrac12(\cdot_c+\cdot_d)\)) structural quantities---archetype count per predicted label \(|J_c|\) (from fixed training archetypes and classifier), training mean mixture-coefficient sum \(\sum_{k\in J_c}N^{-1}\sum_{i\in\mathrm{train}}a^{\mathrm{train}}_{ik}\) (training split), and test sum over other labels \(1-\bar q_{c,c}=\sum_{\ell\neq c}\bar q_{c,\ell}\) (test split)---together with the symmetrized test confusion rate above. Partial rank correlations regressed the 190-pair ranks of \(D^X_{cd}\) and \(U_{cd}\) on an intercept and the covariate ranks via OLS, then took the Pearson correlation of residuals per model before averaging across models. Because label pairs share endpoints, confidence intervals resampled documents (Appendix~\ref{app:method_bootstrap_and_permutation_procedures}).

\subsection{Cross-Model Correspondence and Evaluation Metrics}
\label{app:method_cross_model_evaluation}
\label{app:cross_model_evaluation}

\subsubsection{Validation matching, Procrustes alignment, and archetype and document logit comparisons}
\label{app:method_archetype_correspondence_based_on_document_usage}
\label{app:archetype_correspondence_based_on_document_usage}
\label{app:geometric_and_semantic_correspondence}

Aligning each archetype's validation mixture-coefficient columns across models in identical document order (1,801 documents), we used the Hungarian algorithm \citep{kuhn1955hungarian} to find the one-to-one assignment \(P\) maximizing the sum of uncentered column cosine similarities, denoting the partner of archetype \(k\) by \(p(k)\). The coordinate-alignment map \(T\) was fitted on the paired original embeddings \(X_1,X_2\) of the 14,406 training documents as the uncentered, intercept-free scaled orthogonal Procrustes map \citep{schonemann1966procrustes} minimizing \(\|X_1T-X_2\|_F\) (mapping from lower to higher dimension when dimensions differed): from the thin SVD \(X_1^\top X_2=U\Sigma V^\top\), we set \(R=UV^\top\), \(\alpha=\operatorname{tr}(\Sigma)/\|X_1\|_F^2\), and \(T=\alpha R\), where \(RR^\top=I\) (orthogonal when dimensions match). The same \(T\) was used across all \(K\) for each model pair. Archetypes, affine readouts, matching \(P\), and map \(T\) were all held fixed throughout test evaluation; test ground-truth labels were used to evaluate classification Macro-F1, group documents by label, compute label-wise averages, and form label-conditioned comparisons.

For each matched archetype pair, we computed the test mixture-coefficient Pearson correlation \(u_k\), the training-mean-removed aligned direction cosine \(g_k\), and the Pearson correlation between logit vectors \(s_k\) (equivalently, centered-logit cosine similarity, with the 20 labels in the same order):
\[\begin{aligned}
u_k&=\operatorname{corr}_i(a^1_{ik},a^2_{i,p(k)}),\\g_k&=\cos\bigl((z^1_k-\mu_1)T,\;z^2_{p(k)}-\mu_2\bigr),\\s_k&=\cos(\widetilde S_1(z^1_k),\widetilde S_2(z^2_{p(k)})),
\end{aligned}\]
where \(\mu_1,\mu_2\) are the respective training-embedding means (uncentered aligned direction cosines \(\cos(z^1_k T,z^2_{p(k)})\) are additionally reported for comparison in Figure~\ref{fig:raw_usage_scatter}).
We also evaluated uncentered cosine similarity between mixture-coefficient columns and Pearson correlation of residual mixture coefficients obtained by subtracting each archetype's test mean within each ground-truth label. Figure~\ref{fig:cross_model_atom_agreement}\textup{a} uses uncentered cosine; Figure~\ref{fig:raw_usage_scatter}\textup{a,b} uses raw mixture-coefficient correlation on the horizontal axis, while panel~\textup{c} compares aligned direction similarity and logit correlation. Constant columns were treated as missing. Similarities were averaged equally across matched pairs and then across model pairs. Coupling between pairs of similarities was measured by within-pair Spearman correlation over matched pairs with well-defined (finite) values; scatter plots show Qwen3/Nemotron, and six-pair summaries report the median Spearman correlation across pairs.

For aligned direction comparisons, we subtracted each model's mean training embedding from its archetypes and mapped source archetypes by \(T\). Using the Hungarian algorithm, we found the optimal geometric matching \(P_T\) maximizing the sum of cosine similarities between mapped source and target directions, and computed the fraction of archetypes where \(P\) and \(P_T\) selected the same partner. Pairs were grouped by validation mixture-coefficient cosine similarity prior to \(T\) (in \([0,1]\) for nonnegative columns), splitting them at 0.5 and into within-pair quartiles (Q1--Q4). For document-level comparisons, we computed the cross-model Pearson correlation between logit vectors (centered-logit cosine similarity) on \(X\) and on \(AZ\) for each of the 1,801 test documents, averaging across documents and then equally across the six model pairs.

As a robustness check, we fitted a second scaled orthogonal Procrustes map \(T_{\mathrm{centered}}\) to \(X_j-\mathbf1_N\mu_j\), where \(\mu_j\) is model \(j\)'s training mean. With validation matching \(P\) and its similarity subsets fixed, we compared the cosine between \((z^1_k-\mu_1)T_{\mathrm{centered}}\) and \(z^2_{p(k)}-\mu_2\), and recomputed the optimal geometric matching in these coordinates to measure its agreement with \(P\) (Appendix~\ref{app:cross_supplement_alignment}).

\subsubsection{Same-label rematching controls}
\label{app:predicted_label_rematching}

Given the validation-matched assignment \(P\), we grouped target archetypes by their predicted label. Applying a uniform random permutation \(\pi\) within each block reassigned archetype \(k\) to \(\pi(p(k))\) (including its original partner; singleton blocks remained fixed), preserving both bijectivity and the predicted-label pair of every match. Averaging the Pearson correlation between logit vectors (centered-logit cosine similarity) over all candidates in the same block gave the exact permutation expectation (using all 20 labels, including the predicted label, for the primary comparison). Because matching archetypes with similar predicted-label sharpness can also raise the 20-label logit correlation, for same-predicted-label pairs we additionally computed a complementary comparison restricted to the remaining 19 non-predicted labels (Pearson correlation over those 19 logits, i.e., re-centered cosine similarity) under the same rematching control. Averages were computed across archetypes within each model pair and then equally across model pairs, both over all archetypes and over pairs sharing a predicted label (also verifying whether matched pairs belonged to exchangeable blocks of size \(\geq 2\)). This comparison depends only on the fixed archetypes, affine readouts, and validation-derived matching \(P\). Spearman correlations involving test mixture coefficients (Appendix~\ref{app:method_archetype_correspondence_based_on_document_usage}) used average ranks for ties.

\subsection{Aggregation Units, Null Controls, Confidence Intervals, and Permutation Tests}
\label{app:method_statistical_procedures_and_controls}
\label{app:statistical_procedures_and_controls}

\subsubsection{Units of observation and order of averaging}
\label{app:method_aggregation}
\label{app:aggregation}

Document-level metrics were first aggregated over the 1,801 test documents per model and then averaged equally across the four primary models (the 7,204 instances reflect repeated evaluation of the same 1,801 documents across four models). Label-weighted averages first averaged documents within each label and then equally across all 20 labels. Softmax-interval counts (Appendix~\ref{app:method_topic_named_groups_and_mixture_organization}) pooled matched and total archetype counts across models. Label-pair correlations (Appendix~\ref{app:method_relational_geometry_of_topic_populations}) were ranked within each model prior to averaging.

Cross-model archetype averages weighted matched pairs equally within each model pair and then weighted the six primary pairs equally. Summaries across all five models or all 10 model pairs including OpenAI applied the same averaging order.

\subsubsection{Construction of null controls}
\label{app:method_null_models_and_controls}
\label{app:null_models_and_controls}

\textbf{Reassigning archetype predicted labels in Figure~\ref{fig:within_voting_thresholds}\textup{b}.} At \(K=128\), we generated 999 draws under each of two reassignment schemes. Uniform reassignment preserved each predicted label's archetype count \(|J_c|\). Local reassignment permuted predicted labels within consecutive blocks of four archetypes ranked by their mean training mixture coefficients, breaking ties by archetype index. Under count-only reassignment, the exact expected matching coefficient sum for document \(i\) is \(|J_{y_i}|/K\); under local reassignment, each block's fraction of archetypes predicting \(y_i\) multiplies the document's total mixture coefficient in that block. Figure~\ref{fig:within_voting_thresholds}\textup{b} plots the fraction of documents with \(q_{i,y_i}\geq t\) for \(t=0.00,0.05,\ldots,0.95\) per model (1,801 observed vs.\ \(1{,}801\times999\) null instances).

\textbf{Document permutations with fixed matching and archetype rematching.} For each matched archetype pair, permuting test document order on one side within each ground-truth label removes within-label document pairing while retaining between-label covariance; after subtracting each model's within-label mean, the resulting residual Pearson correlation has exact expectation 0 under this permutation. For uniform archetype rematching on directions or logit vectors, the expectation averages all \(K^2\) valid cells. Map controls held \(P\) fixed and fitted 20 maps \(T\) after permuting training document pairings.

\textbf{Construction-coefficient \(B\) controls.} We compared independent AA with seven controls. Three controls sampled support documents independently for each row and model, permuted the training document columns separately in the two models, or applied the same permutation to both. The remaining four controls used a shared \(B\), taking either the original or a randomized \(B\) from the source or target model. Randomization preserved the positive coefficients and support size in each row. We used the same \(T\) when subtracting each model's training mean. We took the median of 128 draws within each model pair for randomized conditions and the observed value for deterministic conditions, then averaged equally across the six pairs.

\subsubsection{Confidence intervals, permutation tests, and multiple-testing correction}
\label{app:method_bootstrap_and_permutation_procedures}
\label{app:bootstrap_and_permutation_procedures}

\textbf{Linear-classifier readouts and max-coefficient-sum prediction.} At \(K=128\) in Appendix~\ref{app:rq1_readout_retention}, retention metrics (predicted-label agreement, pairwise sign retention, Macro-F1, and paired differences) were bootstrapped 4,000 times with replacement within label groups on the test data; the Macro-F1 difference (max-coefficient-sum minus single-archetype prediction) in Figure~\ref{fig:within_voting_thresholds}\textup{a} used 5,000 stratified draws. Identical document weights were shared across compared methods in each draw, giving pointwise 95\% percentile intervals.

\textbf{Archetype count selection.} Across training and validation documents, we linked documents sharing identical preprocessed body text, normalized subject lines, or message/reply/reference IDs, plus validation documents having 5-gram body Jaccard similarity \(\geq 0.8\) with any other training/validation document. Treating the 1,414 connected components containing validation documents as resampling units, we drew 9,999 paired bootstrap samples (Appendix~\ref{app:method_dictionary_size_and_group_resolution}), recomputing \(H_{\mathrm{val}}(Y)\) and all \(g_K\) per draw. Within each comparison family, let \(j\) index the model and candidate \(K\), and let \(d_j=g_K-0.9g_{256}\). We estimated \(\mathrm{SE}_j\) as the sample standard deviation (\(\mathrm{ddof}=1\)) across the 9,999 bootstrap draws, computed \(m_b=\max_j\{(d^*_{bj}-d_j)/\mathrm{SE}_j\}\) in each draw \(b\), and took its 95th percentile \(c\) to form the one-sided simultaneous lower bounds \(d_j-c\,\mathrm{SE}_j\). This yielded \(c=2.5221\) for the 24 contrasts across the four primary models and \(c=2.5684\) for the 30 contrasts including OpenAI.

\textbf{Correlation metrics (jackknife \(t\)-intervals) and document-logit intervals.} For nonlinear correlation statistics---specifically the 190-pair centroid-distance Spearman correlation (Appendix~\ref{app:rq1_distance_mass}) and fixed-\(P\) matched test mixture-coefficient Pearson correlations (Appendix~\ref{app:cross_pair_results})---naive bootstrap resampling with replacement introduces systematic finite-sample attenuation bias. Averaged across six or ten correlated model pairs at \(K=256\), this shared negative bias exceeds twice the bootstrap standard error, causing the uncorrected 95\% percentile intervals to lie entirely below their respective point estimates and bias-corrected and accelerated (BCa) intervals to saturate in the extreme upper tail. We therefore report delete-1 jackknife 95\% \(t\)-intervals \(\hat\theta\pm t_{\mathrm{df},0.975}\,\widehat{\mathrm{SE}}_{\mathrm{jack}}\) for these correlation metrics: stratified across the 20 labels for document-level resampling (\(\widehat{\mathrm{Var}}_{\mathrm{jack}}=\sum_{c=1}^{20}\frac{n_c-1}{n_c}\sum_{i\in S_c}(\hat\theta_{(-i)}-\bar\theta_c)^2\), \(\mathrm{df}=1{,}781\)) and delete-1-cluster for connected-component resampling (\(\widehat{\mathrm{Var}}_{\mathrm{jack}}=\frac{G-1}{G}\sum_{g=1}^G(\hat\theta_{(-g)}-\bar\theta_{(\cdot)})^2\), \(\mathrm{df}=G-1\)). Because Spearman rank correlation is a non-smooth functional of label-group means, the delete-1 jackknife lacks general consistency guarantees.
We therefore compared its interval widths with those obtained from grouped delete-\(d\) jackknife estimates using \(B\in\{10,20,40,50\}\) groups and five random seeds per value of \(B\).
Across the 20 partitions, the mean interval width exceeded the delete-1 width by 0.00018 for documents and 0.00244 for subject clusters.
The differences varied with \(B\) and across random partitions, with five-seed mean excesses reaching 0.00434 and 0.00930, respectively, at \(B=10\).
All 40 grouped jackknife intervals lay entirely below zero.
Mean-recentered bootstrap intervals were narrower than the delete-1 intervals by 0.00126 and 0.00326, respectively.
Small-sample \(m\)-out-of-\(n\) subsampling exhibited substantial attenuation toward zero. 
All fixed-\(P\) intervals condition on a single validation-estimated matching \(P\) (finite-sample partner turnover in \(P\) is evaluated separately in Appendix~\ref{app:matching_sample_variation}). Cross-model document logit Pearson correlations for \(X\), \(AZ\), and their paired difference \(c_{AZ}-c_X\) at \(K=128,256\) (which do not use \(P\)) used 10,000 unstratified paired document bootstrap draws shared across models and \(K\), and within-model logit retention intervals (reported at \(K=32\) and \(K=128\) in Appendix~\ref{app:rq1_readout_retention}) used 4,000 label-stratified paired draws, yielding pointwise 95\% percentile intervals with archetypes and classifiers held fixed.

\textbf{Permutation tests and Holm correction.} At \(K=16,32,128\), we averaged matching-label coefficient sums across the four primary models (with all five models including OpenAI checked alongside) and ran 9 upper-tailed tests (3 counts \(\times\) 3 controls: count-preserving reassignment, local mean-coefficient reassignment, and test label permutation; Appendix~\ref{app:rq1_named_group_mass}). For unadjusted Spearman correlations between training label centroid distances and cross-label coefficient sums averaged across the four primary models (likewise checked across all five models), we ran 30 lower-tailed tests across 3 counts, 2 pair sets (all 190 label pairs and 28 within-supergroup pairs sharing a top-level 20 Newsgroups prefix among \texttt{comp}, \texttt{rec}, \texttt{sci}, and \texttt{talk}), and 5 controls (the 3 controls above plus simultaneous row/column label permutations globally and within supergroups; Appendix~\ref{app:rq1_distance_mass}). Each test used 999 permutations with \(p=(1+\text{exceedances})/1{,}000\) and Holm correction \citep{holm1979simple} within each test family.

\FloatBarrier

\section{Supplementary Main Results}
\label{app:supplementary_results}

This appendix presents supplementary results for the within-model (Appendix~\ref{app:rq1_results}) and cross-model (Appendix~\ref{app:cross_supplementary_results}) analyses.

\subsection{Detailed Within-Model Results}
\label{app:rq1_results}

We selected \(K\) using the four primary models (EmbeddingGemma 300M, EmbeddingGemma 2, Qwen3-Embedding-8B, and Llama-Embed-Nemotron-8B) and checked whether OpenAI text-embedding-3-large also met the selection criteria at that count. For primary evaluations on the 1,801 test documents, we averaged equally across the four primary models and report five-model averages including OpenAI alongside them.

\subsubsection{Archetype count selection results}
\label{app:k_selection_results}

\begin{figure}[htbp]
  \centering
  \includegraphics[width=\linewidth]{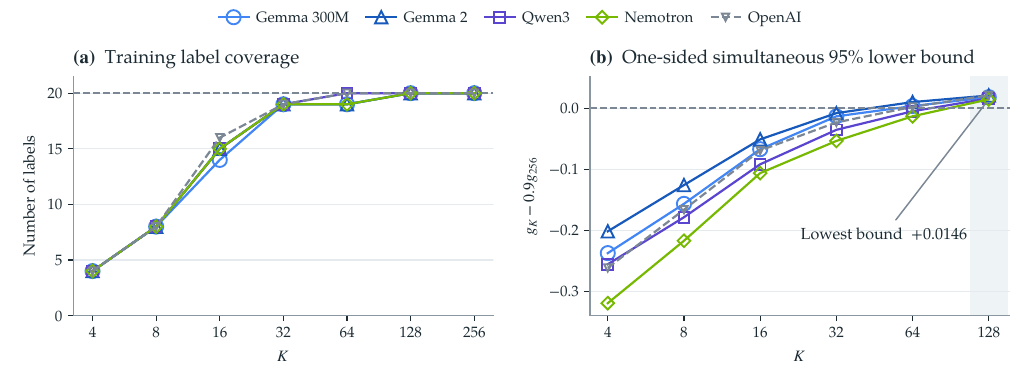}
  \caption{Selection criteria across archetype counts \(K\) for all five models including OpenAI. (a)~Training label coverage (out of 20). (b)~One-sided simultaneous 95\% lower bounds on \(g_K-0.9g_{256}\) over 30 contrasts (five models \(\times\) six smaller counts; \(K=256\) is the reference level). At \(K=128\), the count selected for the four primary models, all five models met both criteria (lowest simultaneous bound \(+0.0146\)).}
  \label{fig:k_selection}
\end{figure}

The smallest candidate satisfying both selection criteria across all four primary models---covering all 20 labels in training construction coefficients and attaining at least 90\% of the \(K=256\) validation loss reduction (Appendix~\ref{app:method_dictionary_size_and_group_resolution})---was \(K=128\). Under the mixture-averaged component log-loss \(\ell_i\) across the four primary models (24 contrasts), the lowest one-sided simultaneous 95\% lower bound was \(-0.0131\) at \(K=64\) (with Nemotron and Qwen3 below zero) and \(+0.0146\) at \(K=128\). At \(K=128\), OpenAI also covered all 20 labels and attained 96.1\% of its \(K=256\) validation loss reduction, with a lower bound of \(+0.0213\) in the five-model, 30-contrast analysis shown in Figure~\ref{fig:k_selection} (five-model lowest bound: \(-0.0132\) at \(K=64\) and \(+0.0146\) at \(K=128\)).

Re-evaluating the same 9,999-draw connected-component bootstrap with the mixture negative log-likelihood \(\ell_i^{\mathrm{mix}}=-\log\sum_k a_{ik}p_{\mathrm{train}}(y_i\mid k)\) lowered the four-model mean loss at \(K=128\) from 1.7844 to 1.2880 nat/doc (mean Jensen gap 0.4964 nat/doc), raising relative reduction from \(g_{128}=0.4032\) to \(g_{128}^{\mathrm{mix}}=0.5692\). Under \(\ell_i^{\mathrm{mix}}\), the 90\% reduction criterion alone was already satisfied at \(K=64\) (lowest simultaneous bound \(+0.0151\) across the four primary models; positive across all five models as well). At \(K=64\), however, while Qwen3 and OpenAI already covered all 20 labels under the construction-coefficient criterion, EmbeddingGemma 300M, EmbeddingGemma 2, and Nemotron still lacked \texttt{talk.religion.misc}, making \(K=128\) the smallest candidate covering all 20 labels simultaneously. Across all eight specification combinations (four primary vs.\ all five models, component loss vs.\ mixture NLL, and empirical validation entropy vs.\ training-prior cross-entropy denominator), the selected count remained \(K=128\).

\subsubsection{Retention of logit relations and classification performance}
\label{app:rq1_readout_retention}

\begin{figure}[htbp]
  \centering
  \includegraphics[width=\linewidth]{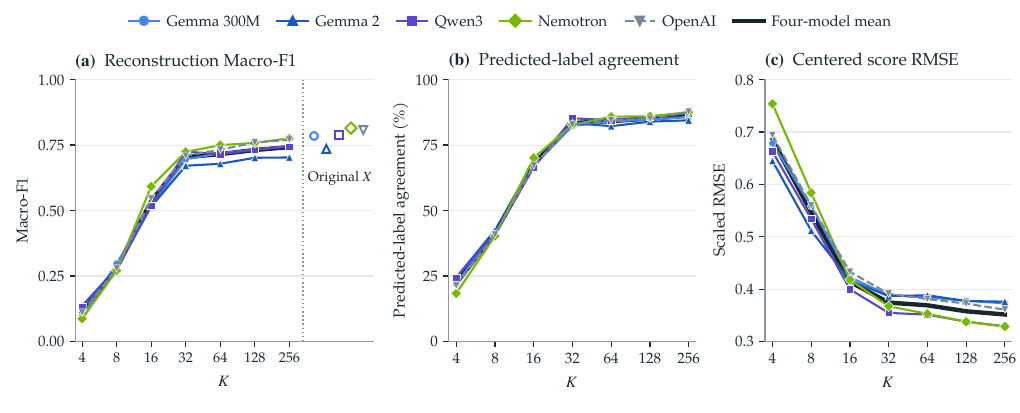}
  \caption{Readout retention across archetype counts \(K=4\) to \(256\) for all five models including OpenAI (1,801 test documents; archetype sets fitted independently at each \(K\)). (a)~Reconstruction Macro-F1 alongside original-embedding (\(X\)) Macro-F1. (b)~Predicted-label agreement between original and reconstructed embeddings. (c)~Centered-logit RMSE normalized by the training centered-logit RMS. Dashed lines show OpenAI; thick lines show the four-model mean.}
  \label{fig:within_retention_curves}
\end{figure}

Increasing \(K\) improved reconstruction Macro-F1, predicted-label agreement, and scaled centered-logit RMSE across both the four primary models and all five models (Figure~\ref{fig:within_retention_curves}), while pairwise logit-difference sign retention rose from 78.12\% at \(K=4\) to 84.70\% at \(K=32\), 85.85\% at \(K=128\), and 86.25\% at \(K=256\) (similar across all five models). However, no document in any model or archetype count preserved all 190 pairwise signs simultaneously. At the individual-model level, predicted-label agreement dipped slightly between \(K=32\) and \(K=64\) for EmbeddingGemma 2 and Qwen3 (Figure~\ref{fig:within_retention_curves}\textup{b}).

At \(K=128\), four-model mean Macro-F1 was \(0.7809\) (95\% CI \([0.7647,0.7964]\)) on original embeddings and \(0.7314\) (\([0.7148,0.7480]\)) on reconstructions, a paired difference of \(-0.0495\) (\([-0.0600,-0.0388]\)); including OpenAI, five-model means were 0.7862 and 0.7370. Across the four primary models, predicted-label agreement was 85.15\% (6,134/7,204 document--model instances; 95\% CI \([83.98\%,86.27\%]\)) and pairwise sign retention was 85.85\% (\([85.66\%,86.03\%]\)). At \(K=256\), four-model own-model reconstruction reached a Macro-F1 of 0.7422 and a logit Pearson correlation of 0.9421.

\paragraph{Retention of document-level logits.}
Even with 32 archetypes, labels with high relative logits on the original document tended to retain high logits on its reconstruction: four-model means reached 0.7041 for Macro-F1, 83.41\% for predicted-label agreement, 0.9281 (95\% CI \([0.9251,0.9309]\)) for logit Pearson correlation, and 0.3744 for training-RMS-scaled centered-logit RMSE. At \(K=128\), logit Pearson correlation averaged 0.9378 (95\% CI \([0.9354,0.9402]\); per-model range 0.930--0.947).

\subsubsection{Archetype selectivity across all models}
\label{app:rq1_atom_response}

\begin{figure}[tbp]
  \centering
  \includegraphics[width=\linewidth]{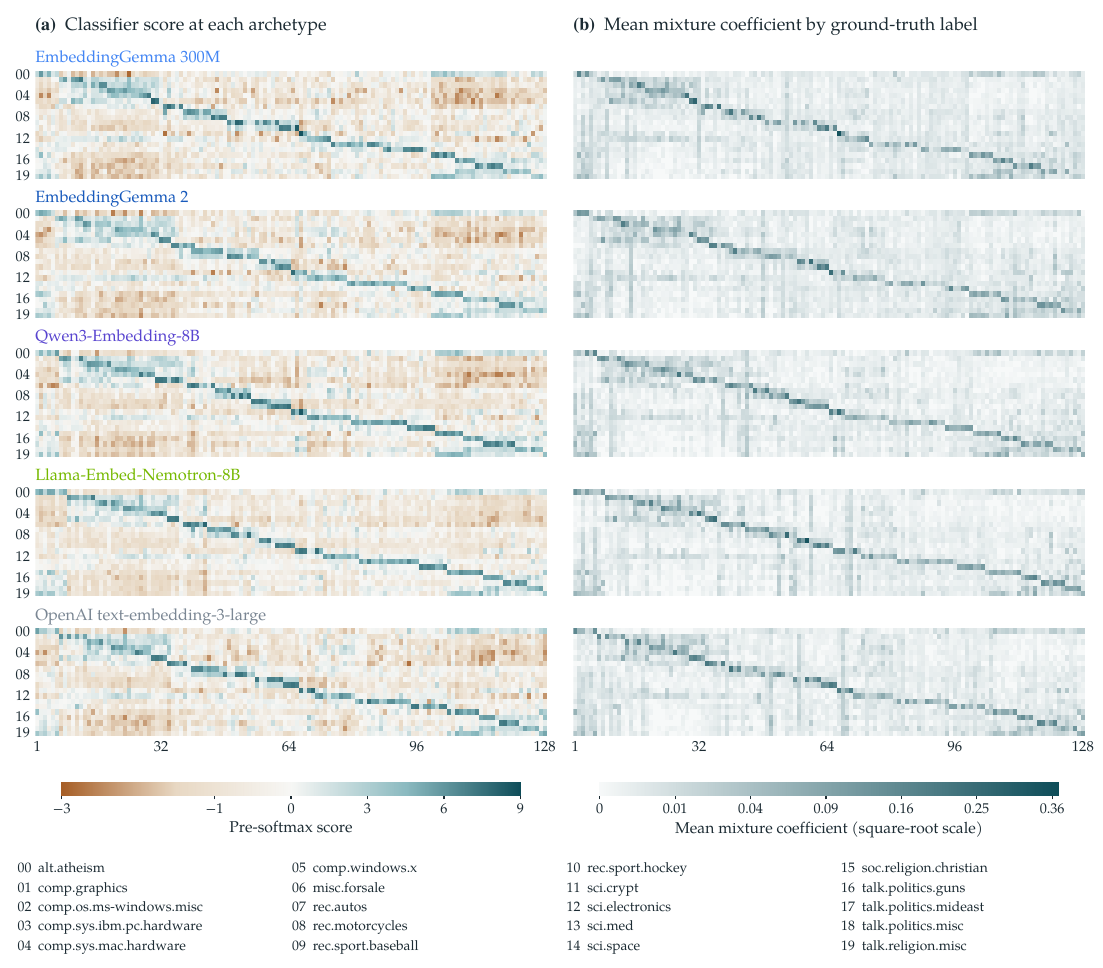}
  \caption[Linear classifier logits and mean mixture coefficients in identical archetype order]{\textbf{Linear classifier logits and mean mixture coefficients in identical archetype order.}\enspace
    Each row shows one model (\(K=128\)): raw 20-label logits at each archetype (left) and mean test mixture coefficients grouped by document ground-truth label (right, square-root color scale). Columns sort archetypes by predicted label and then index, so matching coordinates correspond to the same archetype and label across panels. Row IDs 00--19 follow the same alphabetical newsgroup order as labels 1--20 in Figure~\ref{fig:test_document_mixtures} (with 00 denoting \texttt{alt.atheism}). Logit scales differ across models.}
  \label{fig:rq1_atom_profiles}
\end{figure}

Archetypes strongly dominated by a single label showed much higher agreement between their predicted label and the ground-truth label with the largest mean test mixture coefficient (Figure~\ref{fig:rq1_atom_profiles}). Across the 512 archetypes of the four primary models at \(K=128\) (median maximum temperature-1 softmax probability 0.8245), agreement rose monotonically from 61/116 (52.6\%) below 0.5 and 107/119 (89.9\%) in \([0.5,0.8)\) to 276/277 (99.6\%) at \(\geq 0.8\), reaching 444/512 (86.7\%) overall (all five models including OpenAI: 552/640 overall and 346/348 at \(\geq 0.8\)).

\subsubsection{Document-level convex mixtures, single-archetype comparisons, and null controls}
\label{app:rq1_named_group_mass}
\label{app:rq1_controls}

\begin{figure}[htbp]
  \centering
  \includegraphics[width=\linewidth]{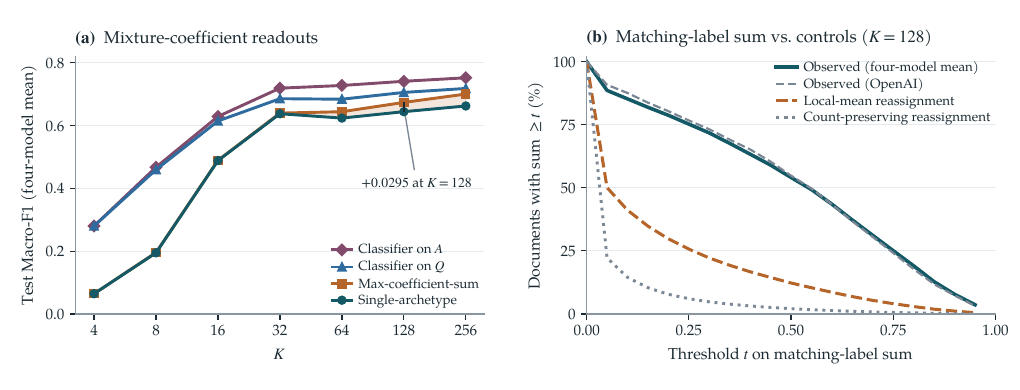}
  \caption{Document classification from mixture coefficients and predicted-label reassignment controls (1,801 test documents per model). (a)~Four-model mean test Macro-F1 across \(K=4\) to \(256\) for four readouts (single-archetype prediction, max-coefficient-sum prediction, and linear classifiers trained separately on \(Q\) or \(A\)); shading highlights the gain of max-coefficient-sum prediction over single-archetype prediction (\(+0.0295\) at \(K=128\), positive in all four models). (b)~Fraction of test documents whose matching-label coefficient sum is at least threshold \(t\) at \(K=128\), comparing observed values (four-model mean and OpenAI) against 999-draw local-mean and count-preserving predicted-label reassignments across the four primary models.}
  \label{fig:within_voting_thresholds}
\end{figure}

At \(K=128\), roughly half of each document's mixture-coefficient sum fell on archetypes predicting its ground-truth label across the four primary models (document mean 0.5009, label mean 0.4904; five-model mean 0.5022; Figure~\ref{fig:within_voting_thresholds}\textup{b}). Across the four primary models, 7,139/7,204 test instances (99.1\%) placed positive mixture coefficients on archetypes spanning at least two predicted labels, while only 65/7,204 (0.9\%) assigned zero total mixture coefficient (identical under a \(\leq 10^{-10}\) threshold) to archetypes predicting other labels; five-model proportions were virtually identical.

\paragraph{Document classification Macro-F1 across readouts.}
At \(K=128\), aggregating coefficients by predicted label (max-coefficient-sum prediction in \(Q\)) improved four-model mean Macro-F1 over single-archetype prediction from 0.6444 to 0.6739, a gain of \(+0.0295\) (95\% CI \([0.0229,0.0361]\), positive in all four models and across all five models; Figure~\ref{fig:within_voting_thresholds}\textup{a}). Linear classifiers trained separately on \(Q\) or \(A\) reached four-model mean Macro-F1 of 0.7057 and 0.7412 (five-model means closely matched).

\paragraph{Reassignment controls for archetype predicted labels.}

Reassigning predicted labels across archetypes shifted the distribution of matching-label coefficient sums toward smaller values (Figure~\ref{fig:within_voting_thresholds}\textup{b}).
Across the four primary models, the mean matching-label coefficient sum dropped from 0.5009 to 0.1694 under local-mean reassignment and 0.0509 under count-preserving reassignment.
For both controls, the four-model means over 999 draws differed from their analytical expectations by less than 0.0002.
Max-coefficient-sum Macro-F1 fell from 0.6739 to 0.2112 and 0.0471, respectively.
The five-model means showed similar decreases. 
At \(K=16,32,128\), observed matching sums exceeded both reassignment controls and test-label permutation controls in all 9 tests (Holm-adjusted one-sided \(p=0.009\) for all 9 tests, both for the four primary models and for all five models).

\subsubsection{Label centroid distances and cross-label mixture coefficients}
\label{app:rq1_distance_mass}

\begin{figure}[htbp]
  \centering
  \includegraphics[width=\linewidth]{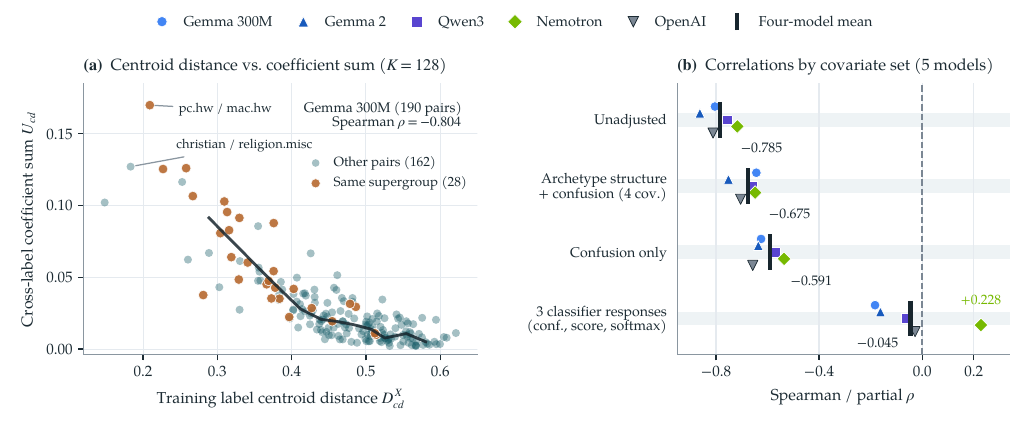}
  \caption{Relationship between training label centroid Euclidean distance \(D^X_{cd}\) and symmetrized cross-label mixture-coefficient sum \(U_{cd}\) (\(K=128\)). (a)~Observed scatter across all 190 label pairs for EmbeddingGemma 300M (Spearman \(\rho=-0.804\)), distinguishing the 28 within-supergroup pairs (\texttt{comp}, \texttt{rec}, \texttt{sci}, \texttt{talk}; ochre) from the remaining 162 pairs (teal), with a 10-bin median trend curve. (b)~Unadjusted Spearman and partial rank correlations across all 190 label pairs per model under four adjustment conditions.
Markers represent individual models, including OpenAI, and vertical bars indicate the four-model means.}
  \label{fig:centroid_distance}
\end{figure}

For label pairs whose training centroids lay closer in Euclidean distance, test documents assigned larger mixture-coefficient sums to archetypes predicting the partner label (Figure~\ref{fig:centroid_distance}). Controlling for three classifier responses on original embeddings \(X\) drove the four-model mean partial Spearman correlation close to zero (turning positive on Nemotron; covariate definitions and partial-rank protocol: Appendix~\ref{app:method_relational_geometry_of_topic_populations}).

Across the four primary models, ranks of the three original classifier responses explained 81--91\% of the variance in training centroid distance ranks. With this strong collinearity, the four-model mean rank correlation moved from \(-0.785\) (unadjusted), \(-0.591\) (confusion only), and \(-0.675\) (four covariates) to \(-0.045\) after adjusting for all three classifier responses (\(+0.228\) on Nemotron; across all five models, from \(-0.790\) to \(-0.041\)), indicating that cross-label mixture-coefficient sums primarily reflect inter-label proximity shared by centroid distances and the original classifier's continuous responses.

Across the four primary models, the unadjusted Spearman correlation averaged \(-0.7845\) (stratified delete-1 jackknife 95\% \(t\)-CI \([-0.8038,-0.7653]\) with training centroids, archetypes, and classifiers fixed; subject-cluster interval \([-0.8058,-0.7633]\)). At \(K=16,32,128\), observed correlations were more negative than all five permutation controls for both all 190 pairs and the 28 within-supergroup pairs (Holm-adjusted one-sided \(p=0.030\) across all 30 tests, both for the four primary models and for all five models).

\subsubsection{Auxiliary evaluation metrics and archetype threshold effects}
\label{app:rq1_auxiliary_metrics}
\label{app:rq1_thresholds}

Auxiliary within-model metrics at \(K=128\) were consistent across encoders: across the four primary models, normalized mutual information (NMI) for top-coefficient assignment against ground-truth labels averaged 0.5601, mean 20-label one-vs-rest AUROC from \(Q\) reached 0.9287, and training-RMS-scaled centered-logit RMSE averaged 0.3578 (all-190 pairwise logit-difference RMSE equals \(\sqrt{40/19}\) times centered-logit RMSE, Appendix~\ref{app:method_fixed_affine_readouts}).

\paragraph{Archetype inclusion thresholds and document classification.}
At \(K=128\), filtering archetypes by maximum temperature-1 softmax probability \(\tau\) slightly raised four-model max-coefficient-sum Macro-F1 from 0.6739 (\(\tau=0\)) to 0.6886 at \(\tau=0.5\), before dropping sharply to 0.5244 at \(\tau=0.9\) as the retained mixture-coefficient sum fell and zero-sum unassigned instances rose to 6.34\% (457/7,204 document--model instances). Classifiers trained on \(Q\) and five-model averages followed the same pattern.

\FloatBarrier

\subsection{Detailed Cross-Model Correspondence Results}
\label{app:cross_supplementary_results}

Primary cross-model summaries average equally across the six pairs of the four primary models, matching archetypes via mixture coefficients on the 1,801 validation documents. Summaries across all 10 pairs including OpenAI are reported alongside the six-pair results.

\subsubsection{Model-pair correspondence, validation-similarity split, and document logits}
\label{app:cross_pair_results}

Across the six primary model pairs, matched test mixture-coefficient Pearson correlation averaged \(0.5707\) at \(K=128\) (stratified delete-1 jackknife 95\% \(t\)-CI \([0.5652,0.5763]\); residual correlation after subtracting within-label means 0.5376) and \(0.5038\) at \(K=256\) (\([0.4978,0.5099]\); residual correlation 0.4813). Including OpenAI, 10-pair raw correlations averaged 0.5822 (\(K=128\)) and 0.5122 (\(K=256\)).

\begin{figure}[htbp]
  \centering
  \includegraphics[width=\linewidth]{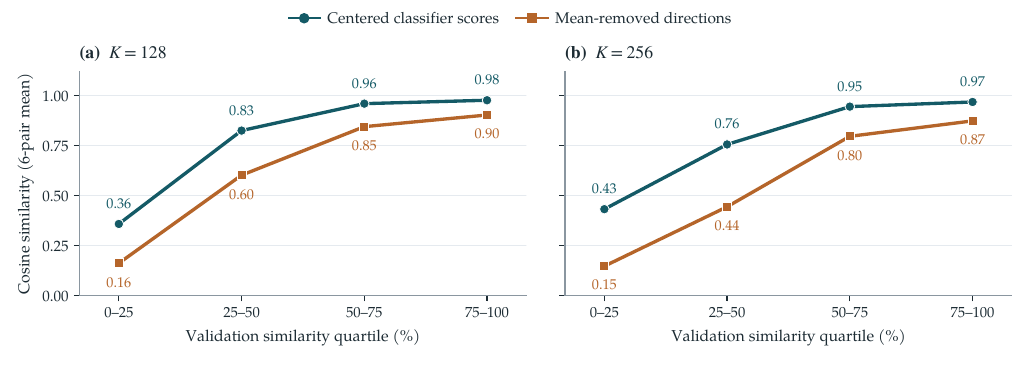}
  \caption{Six-pair mean of logit Pearson correlation and mean-removed aligned direction cosine grouped by within-pair validation mixture-coefficient similarity quartiles prior to \(T\) (0--25\% to 75--100\%). (a)~\(K=128\); (b)~\(K=256\). Both geometric and logit agreement increase monotonically with validation similarity at both values of \(K\).}
  \label{fig:cross_pairs}
\end{figure}

Under the forward scaled Procrustes map \(T\), six-pair training-mean-removed aligned direction cosines averaged 0.6286 (\(K=128\)) and 0.5660 (\(K=256\)) under validation-matched \(P\), closely tracking optimal geometric matching \(P_T\) (0.6414 and 0.5898) and far exceeding uniform \(K^2\)-pair expectations (0.0031 and 0.0043; 10-pair means under \(P\): 0.6395 and 0.5757). Across all archetypes, 20-label logit correlations averaged 0.781 (\(K=128\)) and 0.776 (\(K=256\)) under \(P\) versus 0.030 and 0.042 under uniform pairing. On test documents, cross-model logit correlations for reconstructions \(AZ\) exceeded original embeddings \(X\) in all 10 pairs including OpenAI: six-pair means were 0.9170 for \(X\) versus 0.9329 at \(K=128\) (\(\Delta=+0.0159\), 95\% CI \([0.0140,0.0179]\)) and 0.9348 at \(K=256\) (\(\Delta=+0.0178\), \([0.0159,0.0195]\)), with 10-pair means of 0.9224, 0.9375, and 0.9392. Splitting matched pairs prior to \(T\) at validation mixture-coefficient similarity 0.5 sharply separated high- from low-similarity pairs across geometric and readout metrics (Table~\ref{tab:cross_stratification}), and both geometric and logit agreement increased monotonically across within-pair validation quartiles (Figure~\ref{fig:cross_pairs}).

Direct shift- and scale-sensitive checks confirmed that columnwise correlations of \(A\) are not artifacts of rescaling. 
At \(K=128\), Lin's concordance correlation coefficient (CCC) averaged 0.5509 across all matched archetype pairs, compared with 0.1459 under same-label rematching.
Within the high-similarity subset (\(\geq 0.5\)), the observed CCC averaged 0.7685.
Document-level simplex L1 overlap (\(1-\mathrm{TV}=\sum_k\min(a^1_{ik},a^2_{i,p(k)})\)) averaged 0.4708, compared with 0.1655 under same-label rematching and 0.0320 under uniform permutation.
Results at \(K=256\) showed the same pattern (CCC 0.4835 overall and 0.7402 in the high-similarity subset; L1 overlap 0.4323).

\begin{table}[htbp]
\centering\footnotesize
\caption{Validation-similarity split of matched archetype pairs across the six primary model pairs (\(K=128,256\)). Pairs are split prior to \(T\) at a validation mixture-coefficient cosine similarity of 0.5. Reported are subset share, agreement with optimal geometric matching \(P_T\), training-mean-removed aligned direction cosine, predicted-label agreement, and 20-label logit Pearson correlation.}
\label{tab:cross_stratification}
\setlength{\tabcolsep}{0pt}
\begin{tabular*}{\textwidth}{@{\extracolsep{\fill}}rlrrrrr@{}}
\toprule
\(K\) & Subset & Share (\%) & \(P=P_T\) (\%) & Dir.\ cos & Pred.\ agree (\%) & Logit corr. \\
\midrule
128 & High (\(\geq 0.5\)) & 65.6 & 95.6 & 0.841 & 95.0 & 0.955 \\
128 & Low (\(< 0.5\)) & 34.4 & 43.4 & 0.223 & 32.8 & 0.451 \\
\midrule
256 & High (\(\geq 0.5\)) & 57.1 & 92.7 & 0.812 & 91.8 & 0.948 \\
256 & Low (\(< 0.5\)) & 42.9 & 34.0 & 0.238 & 39.9 & 0.547 \\
\bottomrule
\end{tabular*}
\end{table}

\subsubsection{Staged alignment and construction-coefficient controls}
\label{app:cross_supplement_alignment}

For the two equal-dimension model pairs where directions can be compared before coordinate alignment (Qwen3/Nemotron and EmbeddingGemma 300M/2), combining validation-derived matching \(P\) with training-derived map \(T\) raised training-mean-removed direction cosine to 0.5330--0.7181 across \(K=128,256\). 
All null baselines---same-index pairing, \(P\) alone, \(T\) alone, uniform pairing, and 20 maps \(T\) fitted on document-permuted training sets---remained near zero, with a maximum of approximately 0.0301. Without mean removal, nonzero embedding-mean anisotropy inflated the post-\(T\) null controls to 0.25--0.49 while \(P+T\) reached 0.6777--0.7951.

We next compared independent AA with seven controls that share or permute construction coefficients \(B\) (using the same uncentered \(T\) and pairing corresponding rows in shared-\(B\) controls). Under the uncentered metric, random support documents and separate column permutations exceeded independent AA at \(K=128\) (0.7614 vs.\ 0.7301) and nearly matched it at \(K=256\), because random convex combinations concentrate near each model's nonzero embedding mean (embedding-space anisotropy) whereas AA archetypes form vertices of the fitted inner simplex \(C_Z\) farther from the mean. Subtracting the training mean removed this offset, collapsing both null controls to near zero while preserving strong alignment for independent AA: at \(K=128\), six-pair mean-removed direction cosines were 0.6286 for independent AA, near zero (\(-0.0005\) to \(-0.0004\)) for random supports and separate column permutations, 0.1989 for overlap-preserving common permutations, 0.684 for shared random \(B\), and 0.849--0.893 for shared real \(B\) (with the same ordering at \(K=256\), where independent AA averaged 0.5660). Shared construction coefficients over training documents can therefore also induce strong aligned directional similarity.

To quantify the role of shared training documents when both archetype sets and \(T\) reference the same 14,406 training documents, we measured support-document overlap between \(P\)-matched construction rows \((b_1,b_2)\) and evaluated the exact two-term decomposition \(b_1 Y_1 T - b_2 Y_2 = u + v\) on training-mean-removed training embeddings \(Y_1,Y_2\), where \(u=b_1(Y_1 T-Y_2)\) is alignment error on model~1's support and \(v=(b_1-b_2)Y_2\) is the construction-coefficient difference. At \(K=128\), high-similarity pairs (\(\geq 0.5\)) reached L1 support overlap 0.339 (vs.\ 0.010 in the low-similarity subset), yet Top-1 training-document ID agreement remained 11.1\%, meaning roughly 66\% of the construction-coefficient sum came from different training documents. Pairs sharing no positive-coefficient training documents numbered 226/768 overall (223/264 low; 3/504 high); on these zero-overlap pairs, mean direction cosine (0.1755) and 20-label logit correlation (0.3967) were lower than overall, yet remained positive in all 10 model pairs and above same-label rematching expectations (0.0944 and 0.3436). 
In the two-term decomposition at \(K=128\), mean \(\|u\|\) decreased from 0.529 in the low-similarity subset to 0.271 in the high-similarity subset, and mean \(\|v\|\) decreased from 0.848 to 0.236.
Within the high-similarity subset, the mean inner product \(\langle u,v\rangle\) was negative, and the fraction of pairs with a negative inner product averaged 86.9\% across the six primary model pairs.
Results at \(K=256\) followed the same pattern, with a high-similarity L1 overlap of 0.403, Top-1 training-document ID agreement of 15.4\%, and negative inner products for 87.8\% of high-similarity pairs on average.
Only 18 of the 877 high-similarity pairs shared no support documents. 
Thus, strong high-similarity geometric alignment reflects both partial support overlap and alignment under \(T\); separating shared-sample correspondence from population-level recurrence across disjoint training splits lies outside the present evaluation.

Refitting the alignment map on centered training embeddings changed the six-pair mean direction cosine by less than 0.002 at both \(K=128\) and \(K=256\) (0.6304 and 0.5672). 
Across the two values of \(K\), the largest absolute change in the six-pair mean agreement with optimal geometric matching was approximately 0.52 percentage points overall and 0.23 percentage points in the high-similarity subset (\(\geq 0.5\)).
Larger changes occurred within individual model pairs in the low-similarity subset.
For EmbeddingGemma 300M and Nemotron at \(K=128\), the number of agreements decreased from 26 to 22 among 44 low-similarity pairs.

\subsubsection{Same-label rematching and coupling across mixture coefficients, directions, and logits}
\label{app:conditioned_correspondence}

Even when restricting attention to matched pairs sharing the same predicted label, validation-matched archetypes exceeded exact same-label rematching in every model pair (including all 10 pairs with OpenAI) at both \(K=128\) and \(K=256\), across both all 20 labels and the remaining 19 non-predicted labels. Across the six primary pairs, observed matching versus exact rematching averaged 0.9373 vs.\ 0.8434 over all 20 labels (\(\Delta_{20}=+0.0940\)) and 0.8562 vs.\ 0.6741 over the remaining 19 (\(\Delta_{19}=+0.1820\)) at \(K=128\) (565 pairs), and 0.9241 vs.\ 0.8188 (\(\Delta_{20}=+0.1053\)) and 0.8188 vs.\ 0.6057 (\(\Delta_{19}=+0.2131\)) at \(K=256\) (1,071 pairs, all in exchangeable blocks of size \(\geq 2\)); 10-pair means closely matched (0.9395 vs.\ 0.8395 at \(K=128\); 0.9244 vs.\ 0.8100 at \(K=256\) over 20 labels). Orthogonally decomposing the 20-label logit correlation into the predicted-label peak term and the remaining 19-label term confirmed that the 19 non-predicted labels accounted for 77.3\% (\(K=128\)) and 75.9\% (\(K=256\)) of the gain over same-label rematching.

\begin{figure}[htbp]
  \centering
  \includegraphics[width=\linewidth]{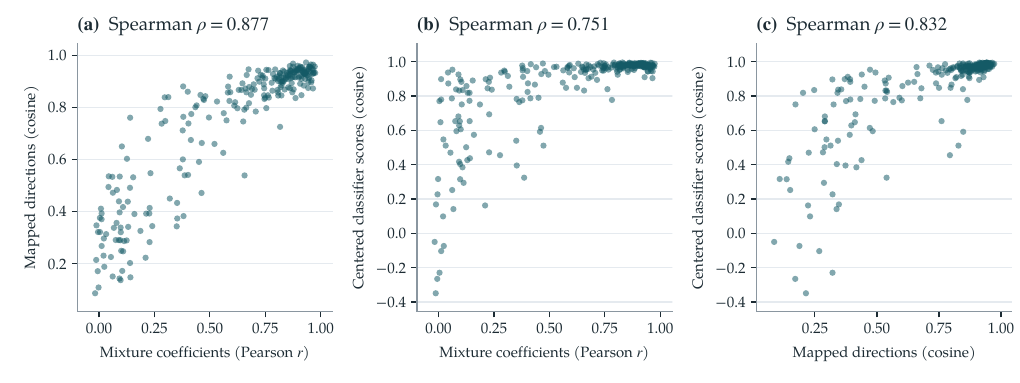}
  \caption{Joint distribution of raw test mixture-coefficient Pearson correlation (1,801 documents), uncentered aligned direction cosine, and logit Pearson correlation (centered-logit cosine) across the 256 validation-matched archetype pairs between Qwen3 and Nemotron, annotated with within-pair Spearman correlations (using training-mean-removed directions, the corresponding Qwen3/Nemotron Spearman correlations are 0.890 for raw mixture vs.\ direction and 0.834 for direction vs.\ logit correlation).}
  \label{fig:raw_usage_scatter}
\end{figure}

Archetype pairs whose mixture coefficients aligned more closely across test documents within the same ground-truth label also exhibited higher logit correlation. Using training-mean-removed aligned directions, within-pair Spearman correlations across all five pairings of raw or residual mixture correlation, aligned direction cosine, and 20-label logit correlation were positive in all 10 pairs at both \(K=128\) and \(K=256\) (six-pair medians 0.782--0.935 at \(K=128\); 0.799--0.930 at \(K=256\)). In particular, the Spearman correlation between within-label residual mixture correlation and logit correlation at \(K=256\) had a six-pair median of 0.799 (range 0.727--0.837; note that within-label document attributes may also contribute to residual correlations). Figure~\ref{fig:raw_usage_scatter} illustrates the unadjusted joint distribution for Qwen3/Nemotron.

\subsubsection{Cross-model mixture-coefficient transfer and \texorpdfstring{\(T\)}{T}-free reconstruction}
\label{app:cross_decoding_transfer}
To evaluate coefficient transfer under the validation-derived matching \(P\) without coordinate alignment \(T\), we applied model~1's test mixture coefficients to the centered logits of model~2's matched archetypes, yielding \(\hat D_{1\to 2}=A_1 P^\top \widetilde S_2(Z_2)\).
The reverse transfer yielded \(\hat D_{2\to 1}=A_2 P \widetilde S_1(Z_1)\).
For each direction, we evaluated Macro-F1 against the test ground-truth labels and computed the Pearson correlation between the transferred logits and the target model's logits on the original test embeddings.
Table~\ref{tab:cross_decoding_transfer} summarizes the results across the 12 primary directions.
For each transfer direction at \(K=128,256\), we generated 200 random rematchings by uniformly permuting target archetypes within groups sharing the same predicted label.
At both values of \(K\), AA outperformed the mean of these same-label rematchings on both Macro-F1 and logit correlation in all 12 primary directions and all eight additional directions involving OpenAI.
Across all 20 directions, mean Macro-F1 was 0.6701 for AA versus 0.6032 for same-label rematching at \(K=128\), and 0.6990 versus 0.6364 at \(K=256\).
The corresponding mean logit correlations were 0.8655 versus 0.7822 and 0.8783 versus 0.7863, respectively.
Across the 12 primary directions at \(K=128\), uniform random permutation over 50 draws yielded a mean Macro-F1 of 0.047 and a mean logit correlation of 0.045.

Across the 12 primary directions, removing the target classifier's label-specific intercepts from both the transferred and original logits (using \(xW_2 H\) for model~2) increased the mean logit correlation to 0.8772 at \(K=128\) and 0.8917 at \(K=256\).
For each test document, we also subtracted the target model's mean centered logits over training documents with the same ground-truth label from both the transferred and original centered logits.
The resulting within-label residual correlations averaged 0.4584 for AA versus 0.2321 for same-label rematching at \(K=128\), and 0.4712 versus 0.1944 at \(K=256\).

By Eq.~\eqref{eq:readout_mixtures}, the transferred centered logits satisfy
\(\hat D_{1\to 2}=\widetilde S_2(\hat X_{1\to 2})\),
where \(\hat X_{1\to 2}=A_1 P^\top Z_2\) is the \(T\)-free cross-model embedding reconstruction in model~2's native space, with each reconstructed embedding lying in \(C_{Z_2}\subseteq C_{X_2}\).
After subtracting the target model's mean training embedding, we evaluated these reconstructions against the original test embeddings across the 12 primary directions.
At \(K=128\), the mean direction cosine was 0.4450 (own-model reconstruction 0.5651, same-label rematching 0.2578), and the mean centered \(R^2\) was 0.2007 (same-label rematching 0.0292).
The embedding and logit transfer evaluations used the same 200 random rematchings per direction at \(K=128\).
Both metrics improved slightly at \(K=256\), with a mean direction cosine of 0.4678 and a mean centered \(R^2\) of 0.2219.

\begin{table}[htbp]
\centering\footnotesize
\caption{Cross-model mixture-coefficient transfer on 1,801 test documents, averaged equally across the 12 directions of the six primary model pairs.
Macro-F1 is evaluated against ground-truth labels.
Logit Pearson correlation and training-RMS-scaled centered-logit RMSE (sRMSE) compare transferred logits with the target model's logits on the original test embeddings.
Within-label residual correlation is computed after subtracting the target model's mean centered training logits for each document's ground-truth label from both logit vectors.
Parentheses in the Macro-F1 and logit correlation columns give the means over 200 random rematchings within predicted-label groups.}
\label{tab:cross_decoding_transfer}
\setlength{\tabcolsep}{0pt}
\begin{tabular*}{\textwidth}{@{\extracolsep{\fill}}rlrrrr@{}}
\toprule
\(K\) & Method & Macro-F1 & \shortstack[r]{Logit\\corr.} & sRMSE & \shortstack[r]{Within-label\\corr.} \\
\midrule
128 & AA & 0.6675 (0.6057) & 0.8612 (0.7811) & 0.4840 & 0.4584 \\
128 & \(k\)-means & 0.6549 (0.6073) & 0.8454 (0.7752) & 0.5082 & 0.4517 \\
128 & Random (shared docs) & 0.6401 (0.5682) & 0.8622 (0.7968) & 0.5521 & 0.2702 \\
128 & Random (independent) & 0.5573 (0.4830) & 0.7976 (0.7408) & 0.6247 & 0.1697 \\
\midrule
256 & AA & 0.6895 (0.6287) & 0.8757 (0.7864) & 0.4697 & 0.4712 \\
\bottomrule
\end{tabular*}
\end{table}

\FloatBarrier

\section{Additional Comparisons, Ablations, and Robustness Checks}
\label{app:additional_comparisons_and_robustness}

\subsection{Comparison with Alternative Points and Same-Rank Low-Rank Approximations}
\label{app:alternative_points}

Using one fixed point set per method on EmbeddingGemma 300M at \(K=16\) and \(K=32\), both AA and \(k\)-means preserved original predictions on more test documents than random anchors (which reached 34.54\% at \(K=16\) and 58.19\% at \(K=32\)). Between AA and \(k\)-means, \(k\)-means led at \(K=16\) (Macro-F1 0.5439 vs.\ 0.5171; predicted-label agreement 69.52\% vs.\ 67.13\%), whereas AA led at \(K=32\) (0.6958 vs.\ 0.6676; 82.29\% vs.\ 79.07\%). Unconstrained rank-15 and rank-31 affine PCA yielded 73.85\% and 86.34\% predicted-label agreement and lower elementwise MSE than all three convex-mixture baselines.

Extending these within-model comparisons to all four primary models at \(K=128\) (Table~\ref{tab:alternative_points}) confirmed both the unconstrained-subspace trade-off and the distinction among convex-hull baselines. Because elementwise MSE scales inversely with dimension \(d\), Table~\ref{tab:alternative_points} reports dimension-invariant centered \(R^2=1-\mathrm{SSE}/\mathrm{TSS}\), variance explained inside the rank-19 linear-classifier subspace \(\operatorname{col}(WH)\) (\(R^2_\parallel\)), reconstruction Macro-F1, logit correlation, and single-point top-coefficient Macro-F1. Unconstrained rank-127 affine PCA attained the highest overall \(R^2\) and readout retention, reflecting the absence of simplex and non-extrapolation constraints. Among simplex-constrained methods, both AA and multi-start \(k\)-means (lowest-inertia solution across 20 restarts) substantially outperformed random anchors. Between AA and \(k\)-means, AA surpassed \(k\)-means in every model on centered \(R^2\), \(R^2_\parallel\), and logit correlation, whereas reconstruction Macro-F1 was nearly tied and \(k\)-means attained higher single-point top-coefficient Macro-F1, consistent with cluster centroids lying closer to label interiors while AA archetypes form vertices of the fitted inner simplex \(C_Z\). Notably, across the four models, the 19-dimensional classifier subspace accounted for only 17.3\% of centered test variance, yet unsupervised AA at \(K=128\) explained 83.5\% of variance inside it (\(R^2_\parallel=0.8346\) vs.\ \(R^2_\perp=0.2021\) outside), placing 95.7\% of its reconstruction residual in the orthogonal complement.

\begin{table}[htbp]
\centering\footnotesize
\caption{Within-model reconstruction at \(K=128\) on 1,801 test documents, averaged equally across the four primary models. Reported are dimension-invariant centered \(R^2\), variance explained inside the rank-19 linear-classifier subspace (\(R^2_\parallel\)), reconstruction Macro-F1, per-document logit Pearson correlation between original embeddings and reconstructions, and single-point top-coefficient Macro-F1.}
\label{tab:alternative_points}
\setlength{\tabcolsep}{0pt}
\begin{tabular*}{\textwidth}{@{\extracolsep{\fill}}lrrrrr@{}}
\toprule
Method & \shortstack[r]{Centered\\\(R^2\)} & \(R^2_\parallel\) & \shortstack[r]{Recon.\\Macro-F1} & \shortstack[r]{Logit\\corr.} & \shortstack[r]{Top-coeff.\\Macro-F1} \\
\midrule
AA & 0.3109 & 0.8346 & 0.7314 & 0.9378 & 0.6444 \\
\(k\)-means & 0.2859 & 0.8229 & 0.7329 & 0.9303 & 0.6637 \\
PCA (rank 127) & 0.5678 & 0.9806 & 0.7606 & 0.9917 & --- \\
Random anchors (shared docs) & 0.2289 & 0.6928 & 0.6584 & 0.9066 & 0.5193 \\
Random anchors (independent) & 0.2306 & 0.6964 & 0.6812 & 0.9072 & 0.5392 \\
\bottomrule
\end{tabular*}
\end{table}

Table~\ref{tab:cross_baselines_k128} compares cross-model correspondence at \(K=128\) across all six primary pairs under the same validation matching and Procrustes pipeline (Appendix~\ref{app:method_cross_model_evaluation}). Model-independent random anchors (sharing only 0--3 training documents by chance per pair) failed to recover strong correspondence and degraded cross-model document logit agreement below original embeddings (\(c_{AZ}=0.8820<c_X=0.9170\)). Likewise, matching-free rank-127 affine PCA lowered document logit correlation below \(X\) in all six pairs (\(c_{AZ}=0.9140\)), showing that the positive document-level gains of AA and \(k\)-means are not reproduced by unconstrained low-rank projection. Sharing the exact same 128 randomly chosen training documents served as a known-anchor control (recovering 128/128 identical document IDs), but required pre-aligned training anchors and yielded weak within-model reconstruction (Table~\ref{tab:alternative_points}).

Between the two independently fitted unsupervised methods (AA and multi-start \(k\)-means), a clear geometric contrast emerged (Table~\ref{tab:cross_baselines_k128}). AA outperformed \(k\)-means in all six primary pairs on high-similarity geometric matching agreement \(P=P_T\) and on same-label logit-correlation gains (\(\Delta_{20}\) and \(\Delta_{19}\)). Because vertices of \(C_Z\) differentiate sub-facets around each label boundary whereas \(k\)-means centroids cluster near label interiors, \(k\)-means raised both the same-label rematching baseline (0.8844 vs.\ 0.8434) and the observed 20-label correlation (0.9581 vs.\ 0.9373), while achieving higher overall \(r\), training-mean-removed direction cosine, and document logit correlation \(\Delta_{\mathrm{doc}}\). In functional mixture-coefficient transfer at \(K=128\) (Table~\ref{tab:cross_decoding_transfer}), AA outperformed multi-start \(k\)-means across all four reported metrics---Macro-F1, logit correlation, sRMSE, and within-label residual correlation---and also surpassed shared-document random anchors on Macro-F1, sRMSE, and within-label residual correlation. Limiting \(k\)-means to five restarts (matching AA's five optimization trials) preserved the same qualitative trade-off.

\begin{table}[htbp]
\centering\footnotesize
\caption{Cross-model correspondence at \(K=128\), averaged equally across the six primary model pairs. For each simplex-constrained method, we estimated \(P\) on 1,801 validation documents and evaluated matched test mixture-coefficient Pearson correlation \(r\) and training-mean-removed aligned direction cosine (Dir.\ cos). The high-similarity subset contains matched pairs with validation mixture-coefficient cosine similarity of at least 0.5; we report its share and its agreement with optimal geometric matching \(P_T\). On pairs sharing a predicted label, \(\Delta_{20}\) and \(\Delta_{19}\) are the observed logit correlations over all 20 labels and over the remaining 19 non-predicted labels minus exact same-label rematching expectations. Document-level gain is \(\Delta_{\mathrm{doc}}=c_{AZ}-c_X\) (\(c_X=0.9170\)); PCA contributes only to this comparison.}
\label{tab:cross_baselines_k128}
\setlength{\tabcolsep}{0pt}
\begin{tabular*}{\textwidth}{@{\extracolsep{\fill}}lrrrrrrr@{}}
\toprule
Method & \(r\) & \shortstack[r]{Dir.\\cos} & \shortstack[r]{High\\(\%)} & \shortstack[r]{High\\\(P=P_T\) (\%)} & \(\Delta_{20}\) & \(\Delta_{19}\) & \(\Delta_{\mathrm{doc}}\) \\
\midrule
AA & 0.5707 & 0.6286 & 65.6 & 95.6 & \(+0.0940\) & \(+0.1820\) & \(+0.0159\) \\
\(k\)-means & 0.5760 & 0.7414 & 70.8 & 88.0 & \(+0.0737\) & \(+0.1324\) & \(+0.0244\) \\
PCA (rank 127) & --- & --- & --- & --- & --- & --- & \(-0.0030\) \\
Random anchors (shared docs) & 0.6895 & 0.6778 & 95.4 & 100.0 & \(+0.1405\) & \(+0.2588\) & \(+0.0025\) \\
Random anchors (independent) & 0.3538 & 0.2316 & 32.2 & 66.4 & \(+0.0643\) & \(+0.0989\) & \(-0.0350\) \\
\bottomrule
\end{tabular*}
\end{table}

\subsection{Local Optimization Stability and Evaluation Splits}
\label{app:stability_and_splits}

\subsubsection{Local stability within one search and across independent seeds}
\label{app:local_stability}

For EmbeddingGemma 300M at \(K=4\), all three pairwise comparisons among two perturbed candidates from the same search lineage and the adopted solution agreed on the predicted labels of all four matched archetypes, with test mixture-coefficient Pearson correlations exceeding 0.99999 for every archetype. Optimization from the other two initializations terminated at higher training loss.

For independent searches from seeds 0 and 1 on the same model at \(K=4\), the maximum Euclidean distance between training-matched archetypes in the original coordinates was \(2.54\times10^{-10}\). The maximum absolute difference between corresponding mixture coefficients across the 1,801 test documents was \(4.66\times10^{-10}\). The predicted labels agreed for all four archetype pairs, and all four logit Pearson correlations equaled 1 to numerical precision. The independent-seed comparison covered one pair of seeds for this model at \(K=4\); given the computational cost and the retention of only the adopted solution per condition (Appendix~\ref{app:method_archetypal_analysis_optimization}), variation across seeds at \(K=128,256\) remains unmeasured.

\subsubsection{Key metrics on validation versus test data}
\label{app:confirmation_splits}

Each split contains 1,801 documents, with no exact preprocessed body text shared across splits. Holding archetypes, linear classifiers, and validation matching \(P\) fixed, four-model and six-pair summaries agreed closely between the validation and held-out test data. At \(K=128\), among archetypes with maximum temperature-1 softmax probability \(\geq 0.8\), the predicted label matched the ground-truth label with the largest mean mixture coefficient for 277/277 archetypes on validation and 276/277 on test. At \(K=32\), mean logit Pearson correlation and scaled centered-logit RMSE were 0.9251 and 0.3752 on validation versus 0.9281 and 0.3744 on test, with the original predicted label retained in 6,004 and 6,009 of 7,204 document--model instances, respectively. At \(K=256\), six-pair median Spearman correlations of residual mixture-coefficient correlation with uncentered aligned direction cosine and with logit correlation were 0.8508 and 0.7973 on validation versus 0.8719 and 0.7990 on test. Same-label rematching logit correlations depend solely on the fixed archetypes, classifiers, and \(P\), and are summarized in Appendix~\ref{app:conditioned_correspondence}.

\subsubsection{Variation across matching document splits and sample sizes}
\label{app:matching_sample_variation}

For the six primary model pairs at \(K=256\), we held archetypes, linear classifiers, and test documents fixed and varied only the document set used to estimate \(P\). Taking 10,000 training documents per pair as the reference matching (test residual mixture correlation 0.4971; six-pair median Spearman \(\rho=0.7928\) against logit correlation), matchings estimated from all 1,801 validation documents agreed with the reference on 69.21\% of the 256 archetypes (residual correlation 0.4813, \(\rho=0.7990\)), closely matching 16 equal-sized training subsets of 1,801 documents sampled without replacement (reference agreement 70.51--73.89\%, residual correlation 0.4785--0.4892, \(\rho=0.7970\)--\(0.8145\)).

\subsubsection{Cross-split near-duplicate/subject checks and test-data cluster bootstrap}
\label{app:split_leakage_and_cluster_bootstrap}

On the 80:10:10 split of 20 Newsgroups---which isolates exact preprocessed bodies within splits---we conducted a post-hoc audit of potential overlap between the 1,801 test documents and the 16,207 training and validation documents. Specifically, we excluded test connected components linked to another split via cross-newsgroup normalized subjects (stripping leading \texttt{Re:}/\texttt{Fw:}/\texttt{Fwd:} prefixes across all 20 newsgroups), word 1--2 gram TF-IDF body cosine similarity (\(\geq 0.80\)), or L2-normalized original-embedding cosine similarity in any of the four primary models (\(\geq 0.90\)). Reply-header identifiers shared zero links across splits, and intermediate criteria (body \(\geq 0.90\), embedding \(\geq 0.95\), four-model mean embedding similarity, and within-newsgroup subject matching) fell within the bounds of the body, embedding, and union exclusions reported below. Note that normalized subjects can also group distinct posts discussing the same topic.

Holding \(Z\), \((W,b)\), and \(P\) fixed without refitting, excluding body near-duplicates (\(\geq 0.80\); 1.9\% excluded) or embedding near-duplicates (\(\geq 0.90\) in any model; 9.7\% excluded) left within-model and cross-model metrics virtually unchanged. Under the union of all criteria (72.6\% excluded, dominated by 70.2\% cross-newsgroup subject links; 494 documents remaining across all 20 labels), all qualitative orderings persisted: at \(K=128\), four-model Macro-F1 remained higher for reconstruction (0.751) than for single-archetype prediction (0.635), and cross-model document logit correlation satisfied \(c_{AZ}>c_X\) at both \(K=128\) and \(K=256\) (\(c_X=0.928\) vs.\ \(c_{AZ}=0.940\) and 0.941). On this 494-document subset, the 190-pair distance--coefficient-sum Spearman correlation moved from \(-0.7845\) to \(-0.6351\), and fixed-\(P\) mixture-coefficient correlations shifted from 0.5707 to 0.5363 (\(K=128\)) and from 0.5038 to 0.4619 (\(K=256\)). Because aggressive filtering alters document composition, these shifts serve as robustness diagnostics rather than causal estimates of leakage.

To test whether training-to-validation overlap affected \(P\) itself, we held \(Z,W,b,T\) fixed and re-estimated \(P_{\mathrm{disjoint}}\) on training-disjoint validation components. Body and embedding exclusions again left all metrics virtually unchanged. Under the union exclusion (572 validation documents retained, a 68\% reduction), overall \(P_{\mathrm{disjoint}}=P_T\) agreement and test correlations attenuated with the smaller sample, but high-similarity (\(\geq 0.5\)) agreement remained strong (88.6\% at \(K=128\); 80.2\% at \(K=256\)) and same-label rematching gains were virtually unchanged (\(\Delta_{20}=+0.0929\) and \(+0.0999\); \(\Delta_{19}\) likewise unchanged). Re-estimated matchings retained 68.4\% (\(K=128\)) and 56.4\% (\(K=256\)) of original partners; on the 494 disjoint test documents, mixture-coefficient correlation moved from 0.5363 to 0.5180 (\(K=128\)) and from 0.4619 to 0.4146 (\(K=256\)). Full refitting of archetypes and classifiers on a thread-disjoint split was not performed.

Finally, to assess within-test document dependence, we compared document-level 95\% CIs with connected-component cluster intervals across all 1,801 test documents---most coarsely, 1,439 cross-newsgroup subject components (max size 8; 84.6\% singletons). Following Appendix~\ref{app:bootstrap_and_permutation_procedures}, we used delete-1 jackknife 95\% \(t\)-intervals for the three correlation metrics (\(\rho, r_{128}, r_{256}\)) and 2,000-draw percentile bootstrap intervals for the other ten metrics (within-model Macro-F1 for \(X\), \(AZ\), and single-archetype prediction, logit correlation, and the coefficient sum over archetypes predicting other labels at \(K=128\), plus cross-model \(c_X\) and \(c_{AZ},\Delta_{\mathrm{doc}}\) at \(K=128,256\)). For \(r_{256}=0.5038\), the 95\% \(t\)-interval widened only modestly from \([0.4978,0.5099]\) over documents to \([0.4948,0.5129]\) over subject clusters; across all 13 metrics, subject-cluster widths were 0.97--1.54 times document-level widths, leaving all qualitative orderings unchanged.

\FloatBarrier

\end{document}